\documentclass[onecolumn]{tamplate/hexafuture}
\usepackage{tabularx,longtable,fontawesome5}
\newcolumntype{L}[1]{>{\raggedright\arraybackslash}p{#1}}
\newcommand{\model}{VisionCoder}
\newcommand{\simenv}{VisionCoder-Sim}
\newcommand{\agent}{VisionCoder Agent}

\title{\fontsize{17.2}{21.5}\selectfont VisionCoder: Reinforcing Physical Understanding\\by Reconstructing the World as Executable Code}
\author{%
\vspace{-0.48cm}%
\centering
    \mbox{Hongcheng Gao$^{*\dagger}$} \quad \mbox{Zelin Zheng$^{*}$} \quad \mbox{Alex Zhou} \quad \mbox{Jay Zhu} \quad \mbox{Shijia Ge} \quad \mbox{Yazhe Wang}\\[3pt]
    \mbox{Xiping Li} \quad \mbox{Jianshu Zeng} \quad \mbox{Di Wu} \quad \mbox{Lingyu He} \quad \mbox{Sihang Wu} \quad \mbox{Xiao He$^{\dagger}$}\\[5pt]
    {\small $^{*}$Equal Contribution \qquad $^{\dagger}$Corresponding Author}\\[4pt]
    {\sffamily\small\color{hexaprimary}\faGlobe\enspace\href{https://hexafuture.ai}{hexafuture.ai}}\endgraf
\vspace{-0.48cm}%
}
\hypersetup{
    pdftitle={VisionCoder: Reinforcing Physical Understanding by Reconstructing the World as Executable Code},
    pdfauthor={Hongcheng Gao, Zelin Zheng, Alex Zhou, Jay Zhu, Shijia Ge, Yazhe Wang, Xiping Li, Jianshu Zeng, Di Wu, Lingyu He, Sihang Wu, Xiao He},
    pdfsubject={Physical understanding from executable 3D object reconstructions},
    pdfdisplaydoctitle=true,
    pdfpagemode=UseNone
}

\begin{document}
\abstract{%
Current approaches to reinforcing physical understanding in multimodal large language models (MLLMs) follow two tracks: physical question answering (QA) training and agentic robot training.
The former scales easily but lacks physical interaction; the latter enables physical interaction, yet couples supervision to specific embodiments, scenes, and tasks, limiting generalization and scalability.
We bridge this gap with Code as Generator, a paradigm in which an MLLM reconstructs an interactive 3D object from video as an executable simulation program.
Executing it in a physics engine verifies feasibility, appearance, and dynamics, strengthening the model's understanding of physical space and how real-world objects behave under interaction.
This scales with 3D assets alone, without human labels, reference code, or robot trajectories.
We build \mbox{\simenv{}} (6,311 interactive objects across 1,309 categories) and train \model{} from Qwen4-35B-A3B via self-bootstrapped supervised fine-tuning (SFT) and agentic reinforcement learning (RL), keeping the vision encoder and projector frozen.
Trained solely on single-object reconstruction, \model{} transfers zero-shot across three unseen domains: cutting 3DHarnessBench Chamfer distance by $37\%$ and raising SigLIP2 to $0.922$; lifting spatial QA on VSI-Bench and MMSI-Bench by $3.4$ and $2.5$ percentage points; and improving robotic manipulation on RoboTwin~2.0, RoboDojo, and RoboCasa365 by up to $5.2$ points, with up to $43\%$ fewer reasoning tokens.
Ablations over training stages and rewards confirm that physics-grounded interaction drives scalable physical understanding.
}
\maketitle
\justifying
\setlength{\parindent}{0pt}

\vspace{-5pt}
\begingroup
\setlength{\intextsep}{2pt}
\captionsetup{skip=4pt}
\begin{figure}[H]
\vspace{5pt}
\centering
\includegraphics[width=0.92\linewidth]{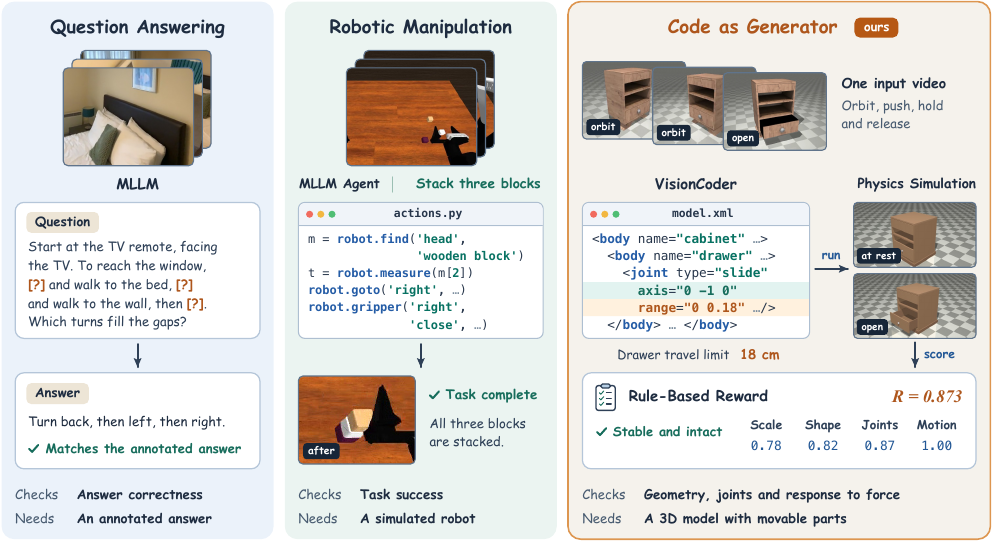}
\caption{\textbf{Three paradigms for reinforcing physical understanding in MLLMs.} Spatial QA (left) supervises isolated answers, while robotic manipulation (center) couples physics with embodiment-specific control. Under Code as Generator (right), \model{} reconstructs a 3D object's appearance and mechanics as an executable simulation program, receiving rule-based physics feedback without human labels or robot data.}
\label{fig:teaser}
\end{figure}
\endgroup
\clearpage

\section{Introduction}
\label{sec:intro}

Post-training multimodal large language models (MLLMs) for physical understanding has largely evolved along two tracks (\cref{fig:teaser}).
The first, physical and spatial question answering (QA) training \citep{chen2024spatialvlm,cheng2024spatialrgpt,yang2024vsibench,yang2025mmsibench,chow2025physbench}, scales readily across visual data yet grades isolated static answers without physical interaction: a model may misjudge metric scale, ignore gravity, or misplace a hinge without dynamical penalty.
The second, agentic robot training for Robot-Use Agents (RUAs) \citep{liu2026agenticroborl,tang2026pear,guo2026fastrua,wang2026nativerua,zhang2026datum,xu2026ruar1}---alongside end-to-end vision-language-action (VLA) policies \citep{brohan2023rt2,kim2024openvla,black2024pi0,lu2025vlarl}---enables physical interaction and strong manipulation performance, yet couples supervision to specific embodiments, scenes, and tasks, limiting generalization and scalability.
This raises a natural question: can we reinforce physical understanding through physical interaction while scaling independently of any robot embodiment or control task?

An object's mechanics, including its metric dimensions, contact stability, kinematic joints, and force response, are intrinsic to the object itself and independent of any manipulator.
Whereas programmatic robot agents write code to command a robot inside a fixed simulator \citep{liang2023cap,gao2026selfevolving,ge2026urai,gao2026hexashell,si2026pyrua}, we invert the loop: under Code as Generator, the MLLM writes an executable simulation program to reconstruct the observed physical object itself.
This links reconstruction directly to physical understanding: the program reproduces the video only when the model internalizes how objects are shaped, supported, and move, strengthening its grasp of the physical world.
Visual shortcuts that fool static renderers break immediately once simulated: a detached lid falls, an interpenetrating cover jams, and a reversed hinge resists applied force.
Because evaluation scores simulated physical behavior against the source 3D asset rather than matching reference code, any simulatable 3D asset becomes a verifiable reinforcement learning (RL) task, scaling directly with 3D assets alone without human labels, reference programs, or robot embodiments.

We instantiate this paradigm in \model{} using \simenv{}, our curated environment of 6,311 interactive 3D objects across 1,309 categories backed by the MuJoCo physics engine \citep{todorov2012mujoco}.
Supervision is governed by a deterministic, physics-gated reward: six hard physical feasibility checks gate all credit, while articulation and force-response dynamics carry $61.1\%$ of the fidelity score.
Inside an interactive multi-turn loop where the model iteratively writes, simulates, and revises its program, we post-train Qwen4-35B-A3B \citep{qwen2026qwen4} via self-bootstrapped supervised fine-tuning (SFT) and on-policy agentic RL, with no external teacher, QA labels, or robot data.
Crucially, we keep the vision encoder and multimodal projector frozen throughout both stages, testing whether simulation-verified reasoning in the language model alone can reshape physical understanding over unchanged visual tokens.

Trained solely on single-object reconstruction, \model{} delivers consistent zero-shot gains across three unseen domains (\cref{tab:main}).
First, its 3D geometric priors and coding discipline generalize beyond simulation syntax to unseen Blender, HTML, and SVG formats, cutting 3DHarnessBench Chamfer distance by $37\%$ ($0.019$ to $0.012$) and raising SigLIP2 from $0.901$ to $0.922$ alongside consistent gains on CC-HARD and DrawAI-Bench Lite.
Second, these priors are internalized rather than tool-dependent: in single-pass, tool-free spatial visual question answering (VQA) over unchanged frozen visual tokens, accuracy rises from $30.3\%$ to $33.7\%$ on VSI-Bench and from $51.0\%$ to $53.5\%$ on MMSI-Bench.
On VSI-Bench, gains concentrate selectively on 3D layout, orientation, and metric scale (up to $+10.8$ percentage points on route planning), while non-geometric subtasks such as counting and appearance order remain near baseline.
Third, these physical priors transfer directly to robotic manipulation without robot data, raising success rates from $54.9\%$ to $60.1\%$ on RoboTwin~2.0, from $26.3\%$ to $29.8\%$ on RoboDojo, and from $9.5\%$ to $11.1\%$ on RoboCasa365.
Crucially, SFT alone degrades manipulation on every suite under official weighting, and appearance-only RL worsens RoboDojo and RoboTwin~2.0 further.
Only physics-verified RL, where motion-dependent terms drive twice as much of the validation reward gain as static geometry, reverses every drop, scales monotonically across RL steps without saturating (\cref{fig:transfer_scaling}), and cuts reasoning tokens on seven of eight benchmarks by up to $43\%$.

Our contributions are as follows:
\begin{itemize}
\item \textbf{The Code as Generator paradigm and \simenv{}.} We introduce a scalable supervision paradigm for physical understanding that grounds learning in physical interaction by turning simulatable 3D assets into closed-loop RL tasks without human labels, reference code, or robot trajectories, instantiated in \simenv{} (6,311 interactive objects across 1,309 categories) with deterministic, physics-gated rewards.
\item \textbf{Agentic RL for physical world understanding.} Inside an interactive multi-turn write-simulate-revise loop with a frozen vision encoder and projector, we train \model{} via self-bootstrapped SFT and MoE-stabilized on-policy RL, raising the physical-check pass rate to $95.7\%$ while scaling downstream physical understanding monotonically across RL steps without saturating.
\item \textbf{Broad zero-shot transfer and efficiency.} Trained solely on single-object reconstruction, \model{} transfers zero-shot across unseen visual coding, tool-free spatial VQA, and robotic manipulation (RoboTwin~2.0, RoboDojo, and RoboCasa365). Unlike SFT and appearance-only RL, which both degrade manipulation, physics-verified RL delivers consistent gains with up to $43\%$ fewer reasoning tokens.
\end{itemize}

\section{Related Work}
\label{sec:related}

\subsection{Visual Coding and Physical 3D Reconstruction}
\label{sec:related_v2c}

Rooted in inverse graphics \citep{kulkarni2015picture,wu2017neural,ellis2018learning,tian2019shapeprograms}, visual coding tasks MLLMs with reconstructing targets as webpages, SVGs, or 3D scenes \citep{si2024design2code,rodriguez2023starvector,liu20263dharnessbench}, refining outputs via execution feedback \citep{yin2026viga,he2026thinkinginblender} or RL on rendering similarity \citep{rodriguez2025rlrf,liu2026refinesvg,yu2026codingdino}.
In parallel, physical 3D reconstruction and real-to-sim pipelines recover geometry, kinematics, or dynamics from images and videos \citep{jiang2022ditto,liu2023paris,liu2025artgs,zhang2024physdreamer,liu2024physgen,chen2024urdformer,dai2024digitalcousins,zhao2024real2code,le2024articulateanything}, while PhysCodeGym \citep{shao2026physcodegym}, RIFT \citep{wu2026rift}, and RoboSimReady \citep{li2026robosimready} benchmark agentic interactive simulation reconstruction.

Yet rendering-based visual coding checks only appearance, allowing visually plausible programs that violate gravity or lack valid joints, while real-to-sim reconstruction pipelines \citep{chen2024urdformer,zhao2024real2code,le2024articulateanything} and interactive simulation benchmarks \citep{shao2026physcodegym,wu2026rift,li2026robosimready} focus on asset recovery or evaluation rather than post-training a general MLLM.
\model{} bridges both by turning simulatable 3D assets \citep{deitke2023objaverse,wang2024grutopia,cao2026physxomni,li2026uniphysgen} into a verifiable RL environment where a general-purpose MLLM reconstructs executable simulation programs scored on both visual appearance and physical dynamics, driving physical understanding that transfers beyond reconstruction.

\subsection{Supervision for Physical Understanding}
\label{sec:related_posttrain}

Supervising physical reasoning in MLLMs has centered on two paradigms.
Spatial QA methods such as SpatialVLM and SpatialRGPT synthesize metric supervision from labeled scenes \citep{chen2024spatialvlm,cheng2024spatialrgpt}, while PhysEvolve \citep{hu2026physevolve} uses executable simulators to generate counterfactual physical QA pairs, complemented by VSI-Bench, MMSI-Bench, and PhysBench \citep{yang2024vsibench,yang2025mmsibench,chow2025physbench}.
Alternatively, video and latent world models learn scene regularities without labels by predicting future pixels \citep{nvidia2025cosmos} or latent video states \citep{assran2025vjepa2,garrido2025intuitive}.

While interactive benchmarks such as EmbodiedLab \citep{gao2026embodiedlab} evaluate whether agents can act to uncover physical properties, existing post-training signals face structural bottlenecks: QA supervision (even simulator-verified) grades question-level answers rather than 3D physical synthesis, whereas world models keep physics implicit in passive forward predictors.
\model{} addresses these limits by externalizing physical inference as an executable simulation program verified under applied forces, yielding a dense, annotation-free RL reward.

\subsection{Robot-Use Agents and Embodied RL Post-Training}
\label{sec:related_rua}

Embodied manipulation with multimodal models spans end-to-end VLA policies trained on demonstrations or robot-in-the-loop RL \citep{brohan2023rt2,kim2024openvla,black2024pi0,lu2025vlarl} and programmatic control frameworks that extend coding agents to physical-world interaction through perception, motion, and evolving tool APIs \citep{liang2023cap,gao2026selfevolving,ge2026urai,gao2026hexashell}.
Building on these interfaces, recent work such as AgenticRoboRL \citep{liu2026agenticroborl}, PEAR/RURL \citep{tang2026pear}, Fast-RUA \citep{guo2026fastrua}, Native-RUA \citep{wang2026nativerua}, Datum \citep{zhang2026datum}, RUA-R1 \citep{xu2026ruar1}, and PyRUA \citep{si2026pyrua} post-trains open-weight MLLMs into native Robot-Use Agents (RUAs) through large-scale simulation RL and synthetic cold starts, achieving strong zero-shot control without teleoperation.

However, existing RUA post-training still optimizes robot-in-the-loop control under specific embodiments, action harnesses, and manipulation suites.
\model{} takes an orthogonal, object-centric route: during training, the synthesized program models the object rather than a robot controller, using zero robot simulators or control rewards, and only at evaluation acts as an RUA via HexaShell.
Rather than specializing to one embodiment, executable 3D physical reconstruction yields broadly transferable priors across visual coding, tool-free spatial VQA, and manipulation, offering an embodiment-free signal complementary to RUA RL.

\section{Method}
\label{sec:method}

\begin{figure}[!t]
\centering
\includegraphics[width=\linewidth]{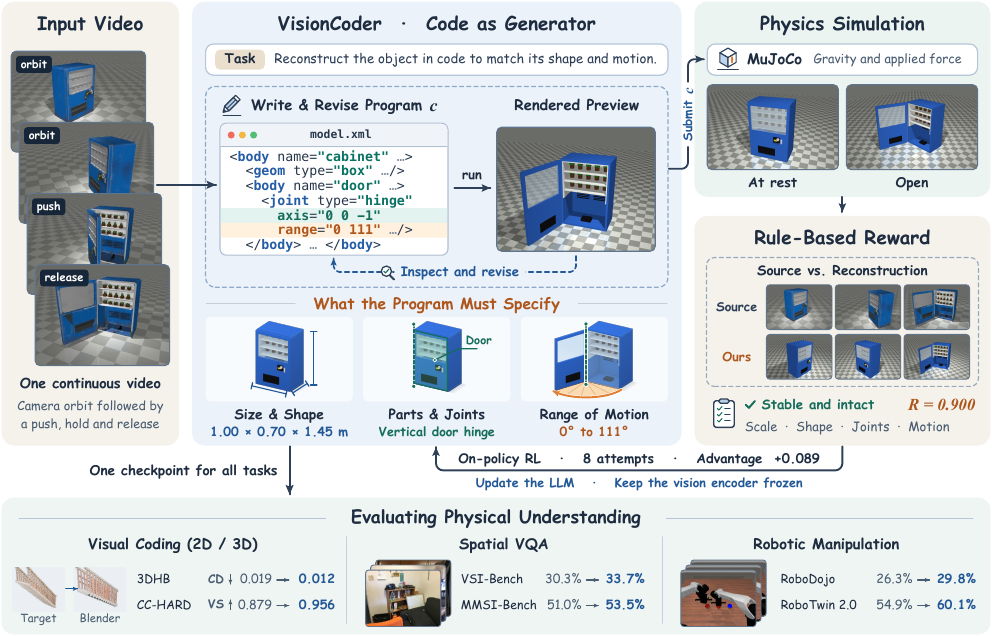}
\caption{\textbf{Overview of the \model{} framework.} Given an interaction video of a 3D object, the model iteratively writes, simulates, and revises an executable simulation program. Deterministic physics simulation scores both visual appearance and physical properties to drive on-policy RL with a frozen vision encoder and projector, transferring zero-shot across visual coding, spatial VQA, and robotic manipulation.}
\label{fig:pipeline}
\end{figure}

\model{} operationalizes post-training for physical understanding around three design principles (\cref{fig:pipeline}): (i) casting physical perception as inverse synthesis of an executable simulation program so that physical beliefs face dynamical consequences without a robot (\cref{sec:formulation,sec:vcsim}); (ii) enforcing a multiplicative physical feasibility gate and dynamics-weighted rules so that policy gradients cannot exploit visual-only shortcuts (\cref{sec:reward}); and (iii) combining a frozen vision backbone with within-object on-policy RL so that all improvements reflect stronger physical reasoning over unchanged visual tokens (\cref{sec:rl}).

\subsection{Task Formulation: Code as Generator}
\label{sec:formulation}

Static images underdetermine physical mechanics: a hinged door and a sliding drawer can share an identical closed appearance while responding differently to contact.
Each task $q=(V,K,m)$ therefore pairs a two-phase video $V$ with a composite keyframe sheet $K$ and minimal scalar metadata $m$ (object category, total mass, and floor grid spacing).
The first phase of $V$ orbits the object at rest on a calibrated checkerboard floor, exposing 3D geometry and metric scale; the second phase pushes each movable part open, holds it, and releases it, revealing kinematic connectivity, joint limits, and force response.

Given $q$, the MLLM must synthesize a single executable simulation program $c$, expressed in MuJoCo's MJCF format \citep{todorov2012mujoco}, whose geometry, contacts, and joints explain both phases simultaneously.
Inferring $c$ from $V$ poses an inverse problem, while executing $c$ in the physics engine $\mathcal S$ solves the forward problem.
Applying an identical suite of physical probes $\mathcal U$ (resting stability checks and controlled force actuations) to the candidate program $c$ and the hidden source 3D asset $c_q^{\mathrm{ref}}$ yields behavioral rollouts
\begin{equation}
    Y_c = \mathcal S(c;\mathcal U), \qquad
    Y_q^{\mathrm{ref}} = \mathcal S(c_q^{\mathrm{ref}};\mathcal U).
    \label{eq:sim_forward}
\end{equation}
Restricting candidates to the physically feasible set $\mathcal C_{\mathrm{phys}}(q)$ defined in \cref{sec:reward}, the reconstruction objective is
\begin{equation}
    c^\star(q) \in \underset{c\in\mathcal C_{\mathrm{phys}}(q)}{\arg\max}\;
    F(Y_c,Y_q^{\mathrm{ref}}),
    \label{eq:objective}
\end{equation}
where $F$ measures geometric and dynamical agreement between the simulated rollouts.
Crucially, $c_q^{\mathrm{ref}}$ is an existing simulatable 3D asset used solely to render $V$ and compute reference physical behavior; it is never exposed as a target program or compared syntactically.
Evaluating behavioral outcomes rather than code tokens allows structurally distinct programs (for instance, primitive assemblies matching the target's scale, silhouette, and kinematics) to receive equal credit, removing any need for authored reference programs.

\subsection{\simenv{} and the Iterative Coding Loop}
\label{sec:vcsim}

\paragraph{Environment construction (\simenv{}).}
Because $c_q^{\mathrm{ref}}$ simultaneously generates the input observation and serves as the behavioral reference, any simulatable 3D asset with movable parts yields a complete supervision task without human annotation.
Curating and physically verifying assets aggregated across six public repositories \citep{deitke2023objaverse,wang2024grutopia,cao2026physxomni,li2026uniphysgen} produces \simenv{}, comprising 6,311 objects across 1,309 categories partitioned into 6,161 training and 150 validation tasks (curation pipeline and source statistics in \cref{app:dataset}).

\paragraph{Closed-loop simulation authoring.}
Synthesizing a physically consistent 3D program in a single open-loop pass is brittle because minor coordinate or pivot errors compound under simulation.
Instead, the policy operates inside an isolated multi-turn harness $\mathcal H$ (\agent{}) providing shell execution, file editing, image inspection, and planning tools (\cref{app:harness}).
This loop allows the model to execute MuJoCo locally to test physical behavior and render multi-view previews, inspect discrepancies against $K$, and iteratively repair geometry and joints before submitting.
The workspace is strictly sandboxed from $c_q^{\mathrm{ref}}$ and the evaluator, and reward is assigned only to the final submitted program.
At turn $t$, given interaction history $h_t=(q,a_1,o_1,\ldots,a_{t-1},o_{t-1})$, the policy samples action $a_t$ and updates the workspace state $z_t$ and observation $o_t$ via
\begin{equation}
    a_t \sim \pi_\theta(\cdot\mid h_t),\qquad
    (z_{t+1},o_t)=\mathcal H(z_t,a_t;q).
    \label{eq:harness_loop}
\end{equation}

\subsection{Physics-Gated Rule-Based Reward}
\label{sec:reward}

Evaluation executes in a separate isolated container under standardized MuJoCo physics settings, mapping a completed trajectory $\tau$ and its final program $c_\tau$ to a deterministic scalar reward in two stages.

\paragraph{Multiplicative physical feasibility gate.}
Soft penalty terms still permit reward hacking: a program with floating lids or interpenetrating parts can collect substantial static silhouette credit while failing catastrophically under gravity.
To ensure policy updates remain confined to physically valid solutions, a submission enters $\mathcal C_{\mathrm{phys}}(q)$ only if it passes all six hard checks: clean MJCF loading, explicit collision geometry, resting equilibrium under gravity (without tipping, sliding, or sinking), absence of interpenetration, persistent kinematic attachment of movable parts, and numerical simulation stability.
Any missing, unparseable, or physically infeasible submission receives zero reward.

\paragraph{Dynamics-weighted fidelity.}
Feasible reconstructions are scored in $[0,1]$ along four complementary axes: metric scale (log-ratio agreement of 3D bounding extents), multi-view shape (silhouette IoU across closed and open poses), articulation (Hungarian-matched joint type, axis, pivot, range, and swept-volume IoU), and force-response behavior (opening threshold, actuation response, post-release resting pose, and stability).
Their weighted sum defines $F$ in \cref{eq:objective}, yielding the gated trajectory reward
\begin{equation}
    R(\tau,q)=
    \begin{cases}
      w_{\mathrm{scale}}s_{\mathrm{scale}}+w_{\mathrm{shape}}s_{\mathrm{shape}}+w_{\mathrm{joint}}s_{\mathrm{joint}}+w_{\mathrm{beh}}s_{\mathrm{beh}},
      & c_\tau\in\mathcal C_{\mathrm{phys}}(q),\\[3pt]
      0, & \text{otherwise},
    \end{cases}
    \label{eq:gated_reward}
\end{equation}
with normalized weights $(w_{\mathrm{scale}},w_{\mathrm{shape}},w_{\mathrm{joint}},w_{\mathrm{beh}})=\frac{1}{18}(3,4,7,4)$ summing to one.
Articulation and force-response behavior thus carry $61.1\%$ of the total score, prioritizing kinematic and dynamical fidelity over static appearance (\cref{app:vcsim}).
Because every term is computed deterministically via non-differentiable physics simulation without learned verifiers, we optimize \cref{eq:gated_reward} with on-policy RL.

\subsection{Two-Stage Self-Bootstrapped Training}
\label{sec:rl}

We post-train Qwen4-35B-A3B \citep{qwen2026qwen4} in two teacher-free stages (self-generated SFT followed by on-policy RL) with zero VQA or robot data.
Both the vision encoder and multimodal projector remain frozen throughout, isolating whether simulation-verified reasoning in the language model alone can reshape physical interpretation over unchanged visual tokens.

\paragraph{Self-bootstrapped SFT cold start.}
Long-horizon multi-turn simulation authoring suffers from sparse early exploration when started directly from a zero-shot policy.
We therefore sample zero-shot trajectories from Qwen4-35B-A3B on the \simenv{} training pool and retain 587 high-scoring trajectories ($R\geq 0.75$) that pass integrity checks and perform active visual self-inspection.
Fine-tuning on these self-generated trajectories yields VisionCoder-SFT, establishing reliable simulation-coding habits without an external teacher (\cref{app:harness}).

\paragraph{Within-object RLOO advantage.}
Because reconstruction difficulty varies sharply across object categories, raw rewards confound policy quality with task complexity.
We instead estimate relative advantages strictly across trajectories sampled on the same object.
Each RL update draws a batch of distinct objects under a three-stage difficulty curriculum (\cref{app:curriculum}) and samples $G=8$ trajectories per object; groups with negligible reward spread ($\max_i R_{qi}-\min_i R_{qi}<0.08$) are skipped to avoid low-signal updates.
For each retained object $q$, the leave-one-out advantage (RLOO) \citep{kool2019rloo,ahmadian2024rloo} compares trajectory $\tau_{qi}$ against its seven peers:
\begin{equation}
    A_{qi}=R_{qi}-\frac{1}{G-1}\sum_{j\ne i}R_{qj},
    \label{eq:rloo}
\end{equation}
rewarding fine improvements in scale, articulation, and behavior even among physically valid rollouts (\cref{fig:rollouts}).

\paragraph{Stabilized MoE policy optimization.}
Running long-horizon rollouts and gradient updates on separate inference and training engines introduces numerical and expert-routing discrepancies in mixture-of-experts (MoE) models that can destabilize on-policy RL.
We eliminate expert-routing drift with rollout routing replay (R3) \citep{ma2026r3} and bound residual log-probability mismatch via truncated importance sampling (TIS) \citep{yao2025tis}.
Let $p_{qik}^{\mathrm{roll}}$ and $p_{qik}(\theta)$ denote the rollout and trainer probabilities of generated token $k$ in trajectory $\tau_{qi}$ under identical prefixes and replayed expert routes.
Over the retained batch $\mathcal B$ and trainable token indices $\mathcal M_{qi}$, each update maximizes
\begin{equation}
    J_{\mathcal B}(\theta)=\frac{1}{N}\!
    \sum_{q\in\mathcal B}\sum_{i=1}^{G}\sum_{k\in\mathcal M_{qi}}
    A_{qi}\,\operatorname{sg}\!\left[\min\!\left(2,\frac{p_{qik}(\theta)}{p_{qik}^{\mathrm{roll}}}\right)\right]\log p_{qik}(\theta),
    \label{eq:rl_obj}
\end{equation}
where $\operatorname{sg}[\cdot]$ denotes stop-gradient and $N=\sum_{q\in\mathcal B}\sum_{i=1}^G |\mathcal M_{qi}|$ normalizes over all trainable tokens.
Optimization hyperparameters and cross-engine stability diagnostics appear in \cref{app:training}.

\section{Experiments}
\label{sec:experiments}

We evaluate whether object-centric post-training on single-object reconstruction in \simenv{} transfers to three unseen domains: out-of-distribution visual coding, tool-free spatial VQA over frozen visual tokens, and robotic manipulation with zero robot data.
After detailing our evaluation setup (\cref{sec:eval_setup}), we report main transfer and reasoning-efficiency results (\cref{sec:main_results}), analyze RL training dynamics and step-wise scaling (\cref{sec:rl_dynamics}), examine domain-specific behavior and qualitative rollouts (\cref{sec:detail_code,sec:detail_embodied,sec:qualitative}), and ablate the physical reward design and agent harness (\cref{sec:ablation}).

\subsection{Experimental Setup}
\label{sec:eval_setup}

For controlled comparison, we evaluate Qwen4-35B-A3B \citep{qwen2026qwen4}, VisionCoder-SFT, and \model{} under matched protocols, keeping identical model weights across all benchmarks without task-specific adaptation:
\begin{itemize}
\item \textbf{Physical reconstruction (\simenv{}).} Mean rule-based reward on the 150-task \simenv{} validation set.
\item \textbf{Visual coding (2D/3D).} Single-image synthesis of Blender Python on 3DHarnessBench \citep{liu20263dharnessbench} (100 tasks, 60-min cap), HTML on CC-HARD \citep{gui2025latcoder} (128 tasks, 100 calls), and editable SVG on DrawAI-Bench Lite \citep{cao2026drawai} (80 tasks, 100 calls), run inside \agent{} with official scorers (2-run mean; invalid submissions receive zero similarity and the official Chamfer penalty).
\item \textbf{Spatial VQA (tool-free).} Single-pass text answering with no tools or code execution, graded by deterministic rules on VSI-Bench \citep{yang2024vsibench} (5,130 video questions, 32 uniform frames, 8-task unweighted mean) and MMSI-Bench \citep{yang2025mmsibench} (1,000 multi-image questions).
\item \textbf{Robotic manipulation.} All reported models are evaluated zero-shot using HexaShell \citep{gao2026hexashell} as the unified agent harness (with prebuilt skills disabled) across RoboDojo \citep{chen2026robodojo} (1,020 episodes: 34 tasks $\times$ 10 layouts $\times$ 3 seeds), RoboTwin~2.0 \citep{chen2025robotwin2} (750 episodes: 50 tasks $\times$ 15 seeds), and RoboCasa365 \citep{nasiriany2026robocasa365} (1,500 episodes: 50 tasks $\times$ 30 seeds), with identical layouts and seeds across models.
\end{itemize}
Published scores \citep{yu2026codingdino,liu20263dharnessbench,cao2026drawai,yang2024vsibench,yang2025mmsibench,cai2025easi} and frontier model evaluations are included for context; because published visual coding and VQA evaluations use external harnesses or inference budgets, all controlled comparisons are drawn strictly among Qwen4-35B-A3B, VisionCoder-SFT, and \model{}.

\subsection{Main Cross-Domain Transfer Results}
\label{sec:main_results}

\begin{table}[!t]
\caption{\textbf{Main cross-domain transfer results.} Zero-shot evaluation across visual coding, tool-free spatial VQA, and robotic manipulation benchmarks; VisionCoder-SFT and \model{} are trained solely on single-object reconstruction in \simenv{}. CD: Chamfer distance, VS: VisualScore, SR: success rate, ``--'': unreported. Best scores among Qwen4-35B-A3B, VisionCoder-SFT, and \model{} (below rule) are in bold.}
\label{tab:main}
\centering
\small
\setlength{\tabcolsep}{5pt}
\renewcommand{\arraystretch}{1.12}
\begin{adjustbox}{max width=\linewidth}
\begin{tabular}{@{}l ccc cc cc@{}}
\toprule
 & \multicolumn{3}{c}{Visual Coding (2D/3D)} & \multicolumn{2}{c}{Spatial VQA} & \multicolumn{2}{c}{Robotic Manipulation} \\
\cmidrule(lr){2-4}\cmidrule(lr){5-6}\cmidrule(l){7-8}
Model & 3DHarnessBench & CC-HARD & DrawAI-Bench Lite & VSI-Bench & MMSI-Bench & RoboDojo & RoboTwin 2.0 \\
 & SigLIP2\,$\uparrow$ / CD\,$\downarrow$ & CLIP\,$\uparrow$ / VS\,$\uparrow$ & SSIM\,$\uparrow$ / Edge F1\,$\uparrow$ & Avg.\,$\uparrow$ & Acc.\,$\uparrow$ & SR\,$\uparrow$ / Score\,$\uparrow$ & SR\,$\uparrow$ \\
\midrule
GPT-6 Astra \citep{openai2026gpt6astra}         & 0.941 / 0.010 & 0.934 / 0.951 & 0.889 / 0.841 & 48.8\% & 69.1\% & 72.2\% / 77.9 & 92.1\% \\
Opus 5.5 \citep{anthropic2026opus55}            & 0.962 / 0.009 & 0.916 / 0.938 & 0.907 / 0.861 & 50.3\% & 74.5\% & 61.2\% / 68.1 & 87.6\% \\
Gemini 3.1 Pro \citep{google2026gemini31pro}    & 0.904 / 0.016 & --            & 0.832 / 0.763 & --     & --     & --            & --     \\
Qwen 3.8 Max \citep{qwen2026qwen38}             & 0.913 / 0.017 & 0.843 / 0.868 & --            & 40.2\% & --     & --            & --     \\
DeepSeek-V4.1-Flash \citep{deepseek2026v41flash}& 0.872 / 0.021 & 0.870 / 0.894 & 0.632 / 0.329 & 38.5\% & 60.2\% & 33.0\% / 40.2 & --     \\
Qwen3.8-27B \citep{qwen2026qwen38}              & 0.436 / 0.073 & 0.822 / 0.768 & 0.604 / 0.165 & 18.3\% & 34.1\% & 16.5\% / 22.4 & --     \\
\midrule
Qwen4-35B-A3B \citep{qwen2026qwen4}             & 0.901 / 0.019 & 0.848 / 0.879 & 0.677 / 0.571 & 30.3\% & 51.0\% & 26.3\% / 31.4 & 54.9\% \\
VisionCoder-SFT                                 & 0.905 / 0.018 & 0.869 / 0.919 & 0.706 / 0.578 & 30.7\% & 50.0\% & 25.4\% / 30.8 & 52.8\% \\
VisionCoder                                     & \textbf{0.922} / \textbf{0.012} & \textbf{0.926} / \textbf{0.956} & \textbf{0.726} / \textbf{0.603} & \textbf{33.7\%} & \textbf{53.5\%} & \textbf{29.8\%} / \textbf{35.0} & \textbf{60.1\%} \\
\bottomrule
\end{tabular}
\end{adjustbox}
\end{table}

\Cref{tab:main} summarizes zero-shot transfer across visual coding, tool-free spatial VQA, and robotic manipulation (full manipulation results including RoboCasa365 appear in \cref{tab:detail_embodied}).
Trained solely on single-object physical reconstruction, \model{} outperforms both Qwen4-35B-A3B and VisionCoder-SFT on every primary metric across all three domains, cutting 3DHarnessBench Chamfer distance by $37\%$ ($0.019 \to 0.012$) and surpassing larger models including Gemini~3.1~Pro and Qwen~3.8~Max on both SigLIP2 and Chamfer distance.

Two structural patterns stand out.
First, SFT and RL behave qualitatively differently: VisionCoder-SFT improves visual coding across the board, consistent with stronger iterative scripting habits, yet produces mixed VQA results (MMSI-Bench drops $51.0\% \to 50.0\%$) and degrades manipulation on both RoboDojo and RoboTwin~2.0.
Physics-verified RL reverses every regression and delivers concurrent gains across all three domains, indicating that static trajectory imitation is insufficient without active physical feedback.
Second, these gains do not stem from spending more test-time compute.
Under matched reasoning-effort settings (\cref{fig:cot}), \model{} uses fewer reasoning tokens than Qwen4-35B-A3B on seven of eight transfer benchmarks, with the largest reductions on the hardest 3D and embodied suites: $43\%$ fewer on RoboTwin~2.0 ($84.1\mathrm{k} \to 48.0\mathrm{k}$) and $40\%$ fewer on 3DHarnessBench ($123.0\mathrm{k} \to 74.1\mathrm{k}$), alongside only a $6\%$ increase on CC-HARD.
RL thus sharpens internal spatial priors and execution decisiveness rather than lengthening trial-and-error search.

\subsection{RL Training Dynamics and Scaling}
\label{sec:rl_dynamics}

\begin{figure}[!t]
\centering
\begin{subfigure}[b]{0.49\linewidth}
  \centering
  \includegraphics[width=\linewidth]{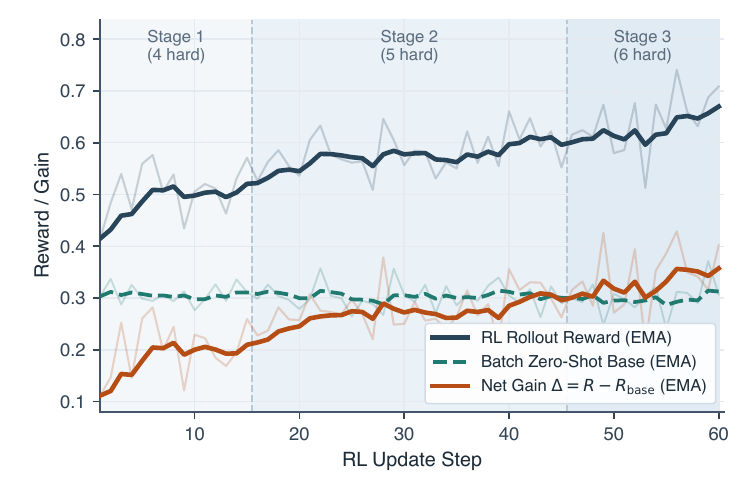}
  \caption{Online training gain under curriculum}
  \label{fig:rl_dynamics_train}
\end{subfigure}\hfill
\begin{subfigure}[b]{0.49\linewidth}
  \centering
  \includegraphics[width=\linewidth]{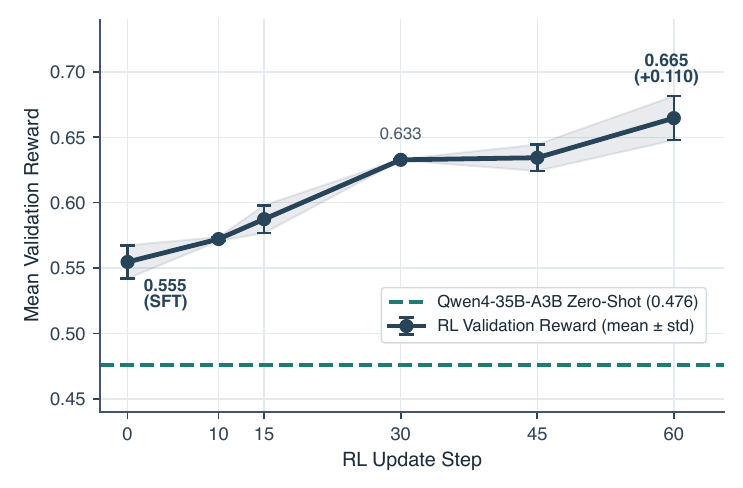}
  \caption{Validation reward}
  \label{fig:rl_dynamics_val}
\end{subfigure}
\caption{\textbf{RL training dynamics on \simenv{}.} Online rollout reward, curriculum zero-shot baseline (4--6 hard objects per batch), and net gain over 60 steps \subref{fig:rl_dynamics_train} (EMA $\alpha=0.25$ over raw values), alongside unsmoothed validation reward \subref{fig:rl_dynamics_val} (mean $\pm 1$ std over two seeds) versus Qwen4-35B-A3B zero-shot (dashed).}
\label{fig:rl_dynamics}
\end{figure}

\begin{figure}[!t]
\centering
\includegraphics[width=0.84\linewidth]{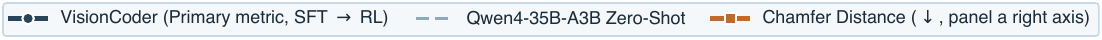}\\[5pt]
\begin{subfigure}[b]{0.3615\linewidth}
  \centering
  \includegraphics[width=\linewidth]{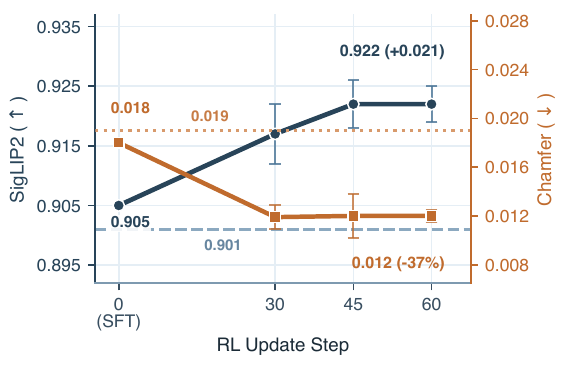}
  \caption{3DHarnessBench (3D Coding)}
  \label{fig:transfer_scaling_3d}
\end{subfigure}\hfill
\begin{subfigure}[b]{0.3052\linewidth}
  \centering
  \includegraphics[width=\linewidth]{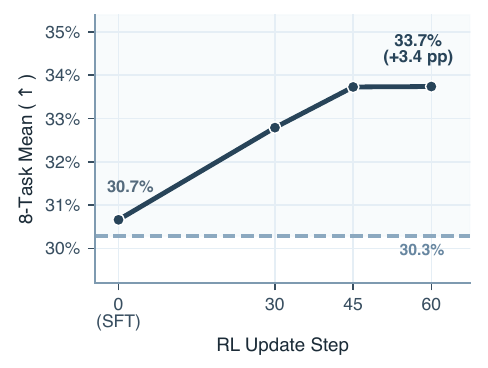}
  \caption{VSI-Bench (Spatial VQA)}
  \label{fig:transfer_scaling_vsi}
\end{subfigure}\hfill
\begin{subfigure}[b]{0.3052\linewidth}
  \centering
  \includegraphics[width=\linewidth]{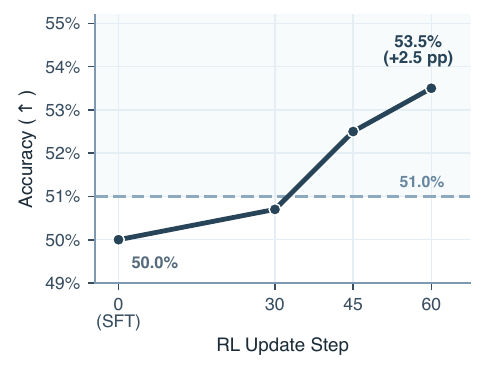}
  \caption{MMSI-Bench (Spatial VQA)}
  \label{fig:transfer_scaling_mmsi}
\end{subfigure}\\[7pt]
\begin{subfigure}[b]{0.3052\linewidth}
  \centering
  \includegraphics[width=\linewidth]{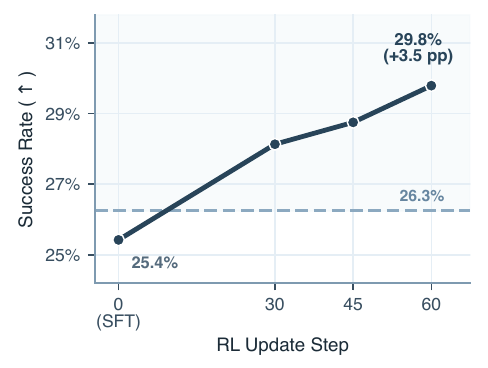}
  \caption{RoboDojo (Manipulation)}
  \label{fig:transfer_scaling_robodojo}
\end{subfigure}\hspace{0.0703\linewidth}%
\begin{subfigure}[b]{0.3052\linewidth}
  \centering
  \includegraphics[width=\linewidth]{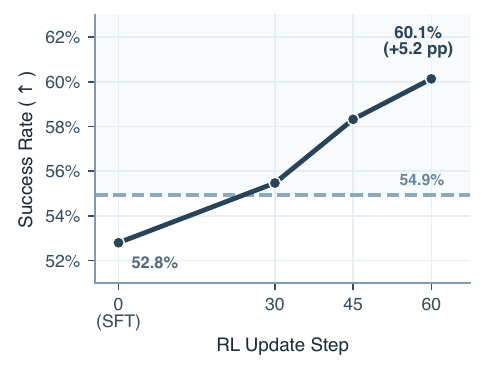}
  \caption{RoboTwin~2.0 (Manipulation)}
  \label{fig:transfer_scaling_robotwin}
\end{subfigure}\hfill
\begin{subfigure}[b]{0.3052\linewidth}
  \centering
  \includegraphics[width=\linewidth]{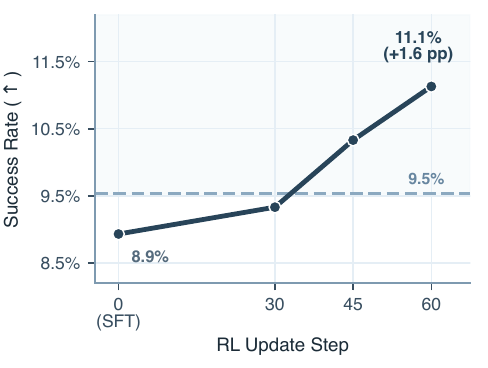}
  \caption{RoboCasa365 (Manipulation)}
  \label{fig:transfer_scaling_robocasa}
\end{subfigure}
\caption{\textbf{Cross-domain performance across RL training steps.} Downstream performance at SFT (step~0) and RL steps~30, 45, and~60 versus Qwen4-35B-A3B zero-shot (dashed) on 3DHarnessBench \subref{fig:transfer_scaling_3d} (dual axes with $\pm 1$ std), spatial VQA \subref{fig:transfer_scaling_vsi}--\subref{fig:transfer_scaling_mmsi}, and robotic manipulation \subref{fig:transfer_scaling_robodojo}--\subref{fig:transfer_scaling_robocasa}.}
\label{fig:transfer_scaling}
\end{figure}

To understand what the policy acquires during RL, and why RL succeeds where SFT stalls, we examine both the 60-step training trajectory on \simenv{} (\cref{fig:rl_dynamics}) and the scaling of intermediate checkpoints on downstream transfer suites (\cref{fig:transfer_scaling}).

\paragraph{Dynamics-driven learning on \simenv{}.}
Across 60 on-policy RL steps (960 distinct objects), the three-stage curriculum raises hard zero-score tasks from 4 to 6 per batch (\cref{app:curriculum}), holding the batch zero-shot baseline $R_{\mathrm{base}}$ flat near $0.30$ (\cref{fig:rl_dynamics}a).
Against this constant floor, online rollout reward climbs from $0.415$ at step~1 to a mean of $0.686$ over the final five steps (tripling net gain $\Delta$ from $+0.112$ to $+0.368$), while validation reward rises from $0.476$ (Qwen4-35B-A3B) and $0.555$ (VisionCoder-SFT) to $0.665$ (\cref{fig:rl_dynamics}b).
Crucially, decomposing the full validation reward gain from SFT (step~0) to step~60 by the weights in \cref{eq:gated_reward} reveals a stark asymmetry: motion-dependent terms drive $2.0\times$ as much weighted gain as static geometry ($66.9\%$ vs.\ $33.1\%$), with force-response behavior climbing $+0.166$ ($0.598 \to 0.765$) and articulation $+0.094$ ($0.513 \to 0.608$) versus $+0.105$ for scale and $+0.085$ for shape.
Conditioning strictly on submissions that pass all six physical checks removes any confound from the rising gate-pass rate ($85.3\% \to 95.7\%$) and makes this asymmetry even sharper (\cref{tab:val_cond} in \cref{app:stability}): static scale ($0.675 \to 0.712$) and shape ($0.664 \to 0.681$) are nearly saturated, whereas articulation ($0.602 \to 0.635$) and force-response behavior ($0.701 \to 0.799$) account for $77.9\%$ of the weighted conditional quality gain ($3.5\times$ static geometry; $2.5\times$ unweighted).
Concurrently (\cref{fig:rl_stability}d in \cref{app:training}), physical-check pass rate climbs from $85.3\%$ (SFT) to $95.7\%$, and proactive wrap-up before the 90-turn cap jumps from $55.3\%$ to $93.3\%$, mirroring the sharp drop in downstream reasoning tokens (\cref{fig:cot}).

\paragraph{Domain-dependent scaling across RL compute.}
Tracking transfer along the RL trajectory (after 30, 45, and 60 RL steps) reveals how different capabilities scale with physical RL (\cref{fig:transfer_scaling}).
On 3DHarnessBench, geometric Chamfer distance captures most of its $37\%$ reduction by step~30 ($0.018 \to 0.012$) while SigLIP2 continues rising through step~45 ($0.905 \to 0.922$).
By contrast, spatial reasoning and embodied control continue scaling well beyond step~30: MMSI-Bench climbs monotonically ($50.0\% \to 50.7\% \to 52.5\% \to 53.5\%$), and RoboTwin~2.0, RoboDojo, and RoboCasa365 all cross above Qwen4-35B-A3B and rise monotonically through step~60 without saturating.
This divergence aligns with the sub-score decomposition above: coarse 3D geometry saturates early, whereas kinematic and force-response priors continue refining with RL compute and directly fuel downstream spatial and manipulation transfer.

\subsection{Visual Coding and Spatial VQA}
\label{sec:detail_code}

Full per-metric breakdowns for visual coding and spatial VQA appear in \cref{app:extended_results} (\cref{tab:detail_vqa,tab:vsi_subtasks,tab:detail_code}). Here we examine the scope and boundaries of transfer in each domain.

\paragraph{Cross-format visual coding: what transfers and what does not.}
Despite training exclusively on MJCF simulation programs, \model{} improves across Blender, HTML, and editable SVG generation.
The full 3DHarnessBench breakdown (\cref{tab:detail_code}) clarifies the boundary of this transfer: Chamfer distance ($0.019 \to 0.012$), SigLIP2 ($0.901 \to 0.922$), and Uni3D similarity ($0.333 \to 0.344$) all improve substantially, whereas median Betti error rises slightly ($0.770 \to 0.824$).
Because \simenv{} relies on primitive assemblies rather than fine surface meshes, physical reconstruction strongly transfers global proportions, metric scale, and surface alignment, while offering less signal for fine topological holes and cavities.
On 2D benchmarks, improved execution discipline and layout consistency lift end-to-end scores across CC-HARD (VisualScore $0.879 \to 0.956$, CLIP $0.848 \to 0.926$) and DrawAI-Bench Lite (SSIM $0.677 \to 0.726$, Edge~F1 $0.571 \to 0.603$).
For context, CodingDINO \citep{yu2026codingdino}, which is trained directly on multi-format visual coding, reports $0.021$ Chamfer, $0.922$ VisualScore, and $0.510$ Edge~F1, compared with $0.012$, $0.956$, and $0.603$ for \model{} (noting differences in base model and training data).

\paragraph{Tool-free spatial VQA: selective 3D internalization.}
VSI-Bench and MMSI-Bench provide a stringent test of representation change: at inference time, code execution and rendering are disabled, and because the vision encoder and projector remained frozen throughout training, the visual tokens entering the language model are strictly identical before and after RL.
Yet \model{} lifts VSI-Bench by $+3.4$ and MMSI-Bench by $+2.5$ percentage points over Qwen4-35B-A3B.
Per-task VSI-Bench attribution (\cref{tab:vsi_subtasks}) rules out generic text-level inflation: gains concentrate sharply on 3D spatial layout, viewpoint orientation, and metric scale, namely Route planning ($+10.8$ percentage points), Room size ($+6.5$), Relative direction ($+6.1$), and Object size ($+5.8$), reversing SFT drops on the first three.
Conversely, tasks orthogonal to single-object 3D geometry act as natural negative controls with near-zero or slight negative shifts (Object count $+0.3$, Appearance order $-2.1$, and uncalibrated room-scale Absolute distance $-1.0$ percentage points).
Enforcing a single physically consistent 3D reconstruction across multi-view frames thus strengthens internal 3D geometric reasoning inside the language model even without test-time tools.

\subsection{Robotic Manipulation}
\label{sec:detail_embodied}

\begin{table}[!t]
\caption{\textbf{Results on robotic manipulation benchmarks.} Zero-shot evaluation for all models using HexaShell as the unified harness (skills disabled) on RoboDojo (1,020 episodes; official and per-task scores), RoboTwin~2.0 (750 episodes), and RoboCasa365 (1,500 episodes). SR: success rate, ``--'': unreported; best among Qwen4-35B-A3B, VisionCoder-SFT, and \model{} in bold.}
\label{tab:detail_embodied}
\centering
\small
\renewcommand{\arraystretch}{1.1}
\begin{adjustbox}{max width=\linewidth}
\begin{tabular*}{\linewidth}{@{\extracolsep{\fill}}l cc c c@{}}
\toprule
 & \multicolumn{2}{c}{RoboDojo} & RoboTwin 2.0 & RoboCasa365 \\
\cmidrule(lr){2-3}\cmidrule(lr){4-4}\cmidrule(l){5-5}
Model & SR\,$\uparrow$ / Score\,$\uparrow$ & SR\,$\uparrow$ / Score\,$\uparrow$ (per task) & SR\,$\uparrow$ & SR\,$\uparrow$ \\
\midrule
GPT-6 Astra \citep{openai2026gpt6astra}          & 72.2\% / 77.9 & 69.0\% / 73.7 & 92.1\% & 63.4\% \\
Opus 5.5 \citep{anthropic2026opus55}             & 61.2\% / 68.1 & 58.5\% / 64.3 & 87.6\% & 42.1\% \\
DeepSeek-V4.1-Flash \citep{deepseek2026v41flash} & 33.0\% / 40.2 & 29.7\% / 36.9 & --     & --     \\
Qwen3.8-27B \citep{qwen2026qwen38}               & 16.5\% / 22.4 & 14.6\% / 20.2 & --     & --     \\
\midrule
Qwen4-35B-A3B \citep{qwen2026qwen4}              & 26.3\% / 31.4 & 22.4\% / 27.2 & 54.9\% & 9.5\% \\
VisionCoder-SFT                                  & 25.4\% / 30.8 & 22.4\% / 27.6 & 52.8\% & 8.9\% \\
VisionCoder                                      & \textbf{29.8\%} / \textbf{35.0} & \textbf{26.8\%} / \textbf{31.8} & \textbf{60.1\%} & \textbf{11.1\%} \\
\bottomrule
\end{tabular*}
\end{adjustbox}
\end{table}

\Cref{tab:detail_embodied} evaluates whether object-centric physical priors acquired without a robot transfer to closed-loop embodied control across RoboDojo, RoboTwin~2.0, and RoboCasa365 under the unified HexaShell harness.

Across all three suites, the exact same SFT-vs-RL split emerges under official weighting: VisionCoder-SFT regresses below Qwen4-35B-A3B on every suite ($26.3\% \to 25.4\%$ on RoboDojo, $54.9\% \to 52.8\%$ on RoboTwin~2.0, and $9.5\% \to 8.9\%$ on RoboCasa365), whereas \model{} reverses every drop and reaches $29.8\%$ ($+3.5$ percentage points; $+4.4$ per task), $60.1\%$ ($+5.2$ over Qwen4-35B-A3B and $+7.3$ over SFT), and $11.1\%$ ($+1.6$ over Qwen4-35B-A3B and $+2.2$ over SFT), while cutting reasoning tokens by $43\%$ on RoboTwin~2.0 and $22\%$ on RoboDojo (\cref{fig:cot}).

This consistent dip-then-surge pattern isolates why physics-verified RL matters for embodied control.
Imitating object-reconstruction transcripts during SFT slightly narrows Qwen4-35B-A3B's general Python control behavior without teaching physical interaction dynamics.
On-policy RL, by contrast, explicitly optimizes metric scale, joint axes, contact clearances, and force responses (\cref{sec:rl_dynamics}), providing the exact object-level spatial constraints required to synthesize valid grasp poses and manipulation trajectories in HexaShell.
At the same time, two boundaries remain clear: a substantial gap persists relative to frontier proprietary models (GPT-6 Astra and Opus~5.5), and multi-object long-horizon kitchen tasks in RoboCasa365 benefit less from single-object pretraining than object-focused suites, pointing naturally toward multi-object reconstruction and downstream RUA RL.

\subsection{Qualitative Analysis}
\label{sec:qualitative}

\begin{figure}[!t]
\centering
\includegraphics[width=.94\linewidth]{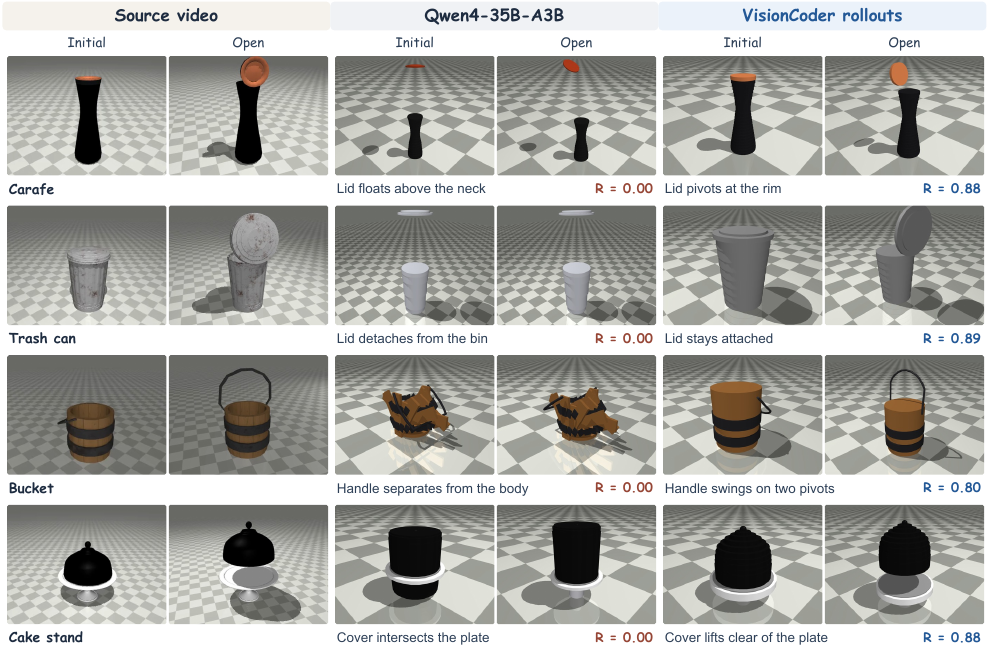}
\caption{\textbf{Qualitative reconstructions on \simenv{}.} Source videos (left), Qwen4-35B-A3B outputs (center, failing physical checks), and \model{} reconstructions (right) shown in initial and actuated poses across four articulated objects.}
\label{fig:cases}
\end{figure}

\paragraph{Resolving physical-constraint failures on \simenv{}.}
\Cref{fig:cases} illustrates why static visual agreement is brittle.
Across four articulated objects (carafe, trash can, bucket, and cake stand), Qwen4-35B-A3B produces coarse silhouettes that roughly resemble the closed targets yet score $R=0.00$ once gravity and applied forces are simulated: lids float detached above rims (carafe, trash can), a handle separates and collapses the assembly (bucket), and a cylindrical cover interpenetrates the serving plate (cake stand).
\model{} resolves each structural failure by anchoring lids on rim hinges, suspending the wire handle across opposing pivots, and separating the stepped dome from the plate, yielding stable, cleanly actuated reconstructions ($R=0.80$--$0.89$).

\begin{figure}[!t]
\centering
\includegraphics[width=.94\linewidth]{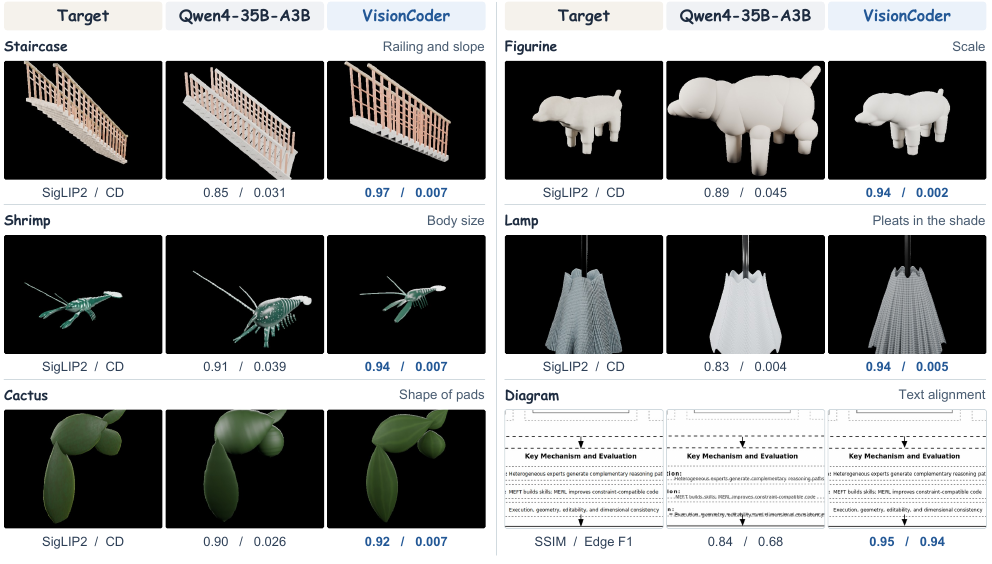}
\caption{\textbf{Qualitative examples of visual coding transfer.} Target images (left) compared with zero-shot generations from Qwen4-35B-A3B (center) and \model{} (right) on 3DHarnessBench (Blender) and DrawAI-Bench Lite (editable SVG).}
\label{fig:transfer}
\end{figure}

\paragraph{Cross-format geometric transfer.}
\Cref{fig:transfer} confirms that this geometric discipline carries over zero-shot to Blender 3D scenes and editable SVG diagrams.
On 3DHarnessBench, \model{} fixes Qwen4-35B-A3B's global scale distortion, skewed angles, and coarse primitive approximations across the figurine, shrimp, staircase, and cactus (cutting Chamfer distance from $0.026$--$0.045$ down to $0.002$--$0.007$ and lifting SigLIP2 to $0.92$--$0.97$).
The lamp case highlights an instructive metric trade-off: \model{} captures fine vertical pleats far better ($\text{SigLIP2}: 0.83 \to 0.94$) despite a negligible Chamfer tick ($0.004 \to 0.005$), illustrating why perceptual and geometric metrics complement one another.
On DrawAI-Bench Lite, \model{} eliminates Qwen4-35B-A3B's colliding labels and erratic text wrapping, aligning every text band cleanly ($\text{SSIM}: 0.84 \to 0.95$, $\text{Edge F1}: 0.68 \to 0.94$).

\subsection{Ablations}
\label{sec:ablation}

We run two controlled ablations to verify (i) that closed-loop physical verification, rather than static visual RL, drives 3D and embodied transfer, and (ii) that our training and evaluation harnesses do not confound the reported gains.

\paragraph{Physical verification vs.\ appearance-only RL.}
To isolate the effect of physical verification, we train an appearance-only RL baseline from the same VisionCoder-SFT initialization for 60 steps.
Both variants share identical task prompts, interaction videos, input metadata, agent harnesses, curriculum object sequences, rollout budgets, and optimization hyperparameters (\cref{app:curriculum}); the only difference lies in the reward function.
Instead of the full physics-gated objective (\cref{eq:gated_reward}), this baseline optimizes only $R_{\mathrm{app}}=(w_{\mathrm{scale}}s_{\mathrm{scale}}+w_{\mathrm{shape}}s_{\mathrm{closed}})/(w_{\mathrm{scale}}+w_{\mathrm{shape}})$, where $s_{\mathrm{closed}}$ is closed-pose multi-view silhouette IoU, removing the physical feasibility gate along with open-pose shape, articulation, and force-response supervision (\cref{tab:ablation}).

\begin{table}[!tb]
\caption{\textbf{Ablation on RL reward design.} Matched 60-step comparison of VisionCoder-SFT (no RL), appearance-only RL (static scale and silhouette IoU without physics checks or motion rewards), and full \model{} across \simenv{} and transfer benchmarks. CD: Chamfer distance, VS: VisualScore, SR: success rate; best per column in bold.}
\label{tab:ablation}
\centering
\small
\setlength{\tabcolsep}{3.5pt}
\renewcommand{\arraystretch}{1.1}
\newcommand{\rewardon}{\checkmark}
\newcommand{\rewardoff}{\textcolor[gray]{0.55}{\scalebox{1.12}{$\times$}}}
\begin{adjustbox}{max width=\linewidth}
\begin{tabular}{@{}cc c cc cc cc@{}}
\toprule
\multicolumn{2}{c}{RL Rewards} & Reconstruction & \multicolumn{2}{c}{Visual Coding} & \multicolumn{2}{c}{Spatial VQA} & \multicolumn{2}{c}{Robotic Manipulation} \\
\cmidrule(r){1-2}\cmidrule(lr){3-3}\cmidrule(lr){4-5}\cmidrule(lr){6-7}\cmidrule(l){8-9}
\multirow{2}{*}{Appearance} & \multirow{2}{*}{Physics} & VisionCoder-Sim & 3DHarnessBench & CC-HARD & VSI-Bench & MMSI-Bench & RoboDojo & RoboTwin 2.0 \\
 & & Reward\,$\uparrow$ & SigLIP2\,$\uparrow$ / CD\,$\downarrow$ & VS\,$\uparrow$ & Avg.\,$\uparrow$ & Acc.\,$\uparrow$ & SR\,$\uparrow$ / Score\,$\uparrow$ & SR\,$\uparrow$ \\
\midrule
\rewardoff & \rewardoff & 0.555 & 0.905 / 0.018 & 0.919 & 30.7\% & 50.0\% & 25.4\% / 30.8 & 52.8\% \\
\rewardon  & \rewardoff & 0.599 & 0.914 / 0.016 & \textbf{0.960} & 32.1\% & 52.4\% & 24.6\% / 29.8 & 50.4\% \\
\rewardon  & \rewardon  & \textbf{0.665} & \textbf{0.922} / \textbf{0.012} & 0.956 & \textbf{33.7\%} & \textbf{53.5\%} & \textbf{29.8\%} / \textbf{35.0} & \textbf{60.1\%} \\
\bottomrule
\end{tabular}
\end{adjustbox}
\end{table}

\Cref{tab:ablation} reveals a clean three-tier separation in how strongly each domain depends on physical verification.
First, on pure 2D visual synthesis (CC-HARD), appearance-only RL raises end-to-end VisualScore from $0.919$ to $0.960$, matching full \model{} ($0.956$) and confirming as a positive control that the appearance-only policy is well optimized for purely visual coding.
Second, on 3D geometry and tool-free spatial VQA, appearance-only RL captures only $40\%$ of the \simenv{} gain ($0.555 \to 0.599$ vs.\ $0.665$), one-third of the 3DHarnessBench Chamfer reduction ($0.018 \to 0.016$ vs.\ $0.012$), and roughly half of the VSI-Bench lift ($30.7\% \to 32.1\%$ vs.\ $33.7\%$; MMSI-Bench $50.0\% \to 52.4\%$ vs.\ $53.5\%$), because static silhouettes still permit floating or interpenetrating parts that gravity and contact rule out.
Third, and most decisively, robotic manipulation shows a sharp divergence: appearance-only RL degrades performance further below VisionCoder-SFT on both RoboDojo ($25.4\% \to 24.6\%$, Score $30.8 \to 29.8$) and RoboTwin~2.0 ($52.8\% \to 50.4\%$), widening the drop below Qwen4-35B-A3B ($26.3\%$ and $54.9\%$).
Adding physical checks, articulation, and force-response rewards reverses this drop decisively, surpassing appearance-only RL by $+5.2$ percentage points on RoboDojo ($24.6\% \to 29.8\%$, Score $+5.2$) and $+9.7$ points on RoboTwin~2.0 ($50.4\% \to 60.1\%$).
Despite achieving comparable performance on 2D visual coding, appearance-only RL and physics-verified RL exhibit opposite transfer trends on robotic manipulation.
Consistent with the $3.5\times$ gate-conditioned dynamics-to-geometry gain ratio in \cref{sec:rl_dynamics}, this divergence provides strong evidence against generic benefits of additional RL training or shared coding practice as sufficient explanations for the observed manipulation gains; instead, the content of the reward signal plays a critical role in determining which capabilities transfer to embodied control.

\paragraph{Harness control (training and inference).}
To confirm that gains reside in learned weights rather than our agent harness, we evaluate identical Qwen4-35B-A3B weights under Codex CLI and \agent{}, then hold \agent{} fixed across Qwen4-35B-A3B, VisionCoder-SFT, and \model{} (\cref{tab:stages}).
Switching harnesses with weights fixed yields only minor, non-directional fluctuations (near-ties on \simenv{} and 3DHarnessBench, slight Codex CLI edges on 2D CLIP/SSIM, and an \agent{} edge on DrawAI Edge~F1), whereas SFT and RL under the fixed \agent{} lift every metric consistently (e.g., \simenv{} $0.476 \to 0.665$, Chamfer $0.019 \to 0.012$, CC-HARD VisualScore $0.879 \to 0.956$).
Because tool-free spatial VQA and HexaShell manipulation also run outside \agent{}, neither our training loop nor evaluation harness confounds the reported transfer gains.

\begin{table}[!tb]
\caption{\textbf{Ablation on inference harness and post-training stage.} Comparison of Codex CLI and \agent{} under identical Qwen4-35B-A3B weights (first two columns), and across post-training stages under the fixed \agent{} (last three columns). All values report 2-run means; best per row in bold.}
\label{tab:stages}
\centering
\small
\renewcommand{\arraystretch}{1.06}
\begin{adjustbox}{max width=\linewidth}
\begin{tabular}{@{}lcccc@{}}
\toprule
 & \multicolumn{2}{c}{Qwen4-35B-A3B \citep{qwen2026qwen4}} & & \\
\cmidrule(lr){2-3}
Benchmark $\cdot$ metric & Codex CLI & VisionCoder Agent & VisionCoder-SFT & VisionCoder \\
\midrule
VisionCoder-Sim (val) $\cdot$ Reward\,$\uparrow$ & 0.474 & 0.476 & 0.555 & \textbf{0.665} \\
3DHarnessBench $\cdot$ SigLIP2\,$\uparrow$   & 0.903 & 0.901 & 0.905 & \textbf{0.922} \\
3DHarnessBench $\cdot$ Chamfer\,$\downarrow$ & 0.019 & 0.019 & 0.018 & \textbf{0.012} \\
CC-HARD $\cdot$ CLIP\,$\uparrow$             & 0.859 & 0.848 & 0.869 & \textbf{0.926} \\
CC-HARD $\cdot$ VisualScore\,$\uparrow$      & 0.884 & 0.879 & 0.919 & \textbf{0.956} \\
DrawAI-Bench Lite $\cdot$ SSIM\,$\uparrow$        & 0.690 & 0.677 & 0.706 & \textbf{0.726} \\
DrawAI-Bench Lite $\cdot$ Edge F1\,$\uparrow$     & 0.530 & 0.571 & 0.578 & \textbf{0.603} \\
\bottomrule
\end{tabular}
\end{adjustbox}
\end{table}

\section{Conclusion}
\label{sec:conclusion}

We introduced Code as Generator, a post-training paradigm for physical understanding that teaches multimodal large language models about the physical world by requiring them to reconstruct interactive 3D objects from video as executable simulation programs.
Instantiated in \simenv{} (6,311 tasks across 1,309 categories) with deterministic, physics-gated rewards, our teacher-free SFT and agentic RL pipeline relies solely on simulatable 3D assets and physics rules, scaling naturally with assets and compute without reference programs, human labels, or robot trajectories.
With a frozen vision encoder and projector, \model{} transfers zero-shot across unseen visual coding formats, tool-free spatial VQA (selectively boosting 3D layout, orientation, and metric scale), and three simulated robotic manipulation suites.
Across these benchmarks, physics-verified RL reverses VisionCoder-SFT regressions under official weighting, scales monotonically across RL steps, and cuts reasoning tokens on seven of eight suites (\cref{fig:transfer_scaling,fig:cot}).
A controlled appearance-only RL ablation further confirms that physical verification, rather than static visual fitting, is decisive for embodied transfer, outperforming appearance-only RL by $+5.2$ and $+9.7$ percentage points on RoboDojo and RoboTwin~2.0.
Together, these results show that object-intrinsic physical priors can be decoupled from robot embodiment and acquired scalably in simulation as a general foundation complementary to robot-in-the-loop training.

\clearpage
\pdfbookmark[1]{References}{visioncoder-references}
\renewcommand{\bibfont}{\small}
\setlength{\bibsep}{3pt plus 0.3pt minus 0.2pt}
\bibliographystyle{plainnat}
\bibliography{references}

\clearpage
\appendix
This appendix supplements the main text across four sections: \cref{app:env} details the curation of \simenv{} and the deterministic physics evaluator; \cref{app:training} documents the agent harness, SFT/RL hyperparameters, cross-engine stability diagnostics, and curriculum/RLOO design; \cref{app:efficiency} summarizes per-benchmark inference reasoning cost across all eight transfer suites; and \cref{app:extended_results} reports the full spatial VQA and visual coding benchmark tables.

\section{\simenv{} Environment and Rule-Based Evaluator}
\label{app:env}

\subsection{Dataset Construction and Asset Curation}
\label{app:dataset}

We construct \simenv{} from six public articulated 3D asset repositories (grouped into five sources in \cref{tab:dataset}, combining SimReady and Palatial) through a three-stage filtering pipeline: (i) standardizing metric units, coordinate frames, and joint conventions; (ii) filtering noisy or malformed asset metadata with an MLLM; and (iii) verifying visible part actuation in rendered two-phase interaction videos.
Every surviving reference asset is then verified through the physical feasibility checks and self-scoring protocol in \cref{app:vcsim}.
\Cref{tab:dataset} summarizes asset retention across sources, yielding 6,311 curated objects spanning 1,309 categories (6,161 training and 150 validation tasks).
On the validation set (\cref{tab:stages}), zero-shot Qwen4-35B-A3B achieves a mean reward of $0.476$.

\begin{table}[!htbp]
\caption{\textbf{Composition of the \simenv{} dataset.} Verified interactive 3D assets from six public repositories (grouped into five sources), yielding 6,311 tasks across 1,309 categories (6,161 train / 150 validation).}
\label{tab:dataset}
\centering
\small
\renewcommand{\arraystretch}{1.12}
\begin{tabular}{@{}lrrrr@{}}
\toprule
Asset source & Candidates & Metadata filter & Video check & Curated \\
\midrule
Objaverse (Articulated) \citep{deitke2023objaverse} & 12,173 & 6,218 & 5,052 & 4,745 \\
PhysX-Omni \citep{cao2026physxomni}                 & 2,365  & 884   & 673   & 612 \\
UniPhysGen \citep{li2026uniphysgen}                 & 1,903  & 739   & 475   & 441 \\
GRUtopia \citep{wang2024grutopia}                   & 835    & 558   & 416   & 414 \\
SimReady / Palatial                                 & 514    & 168   & 110   & 99 \\
\midrule
Total                                               & 17,790 & 8,567 & 6,726 & 6,311 \\
\bottomrule
\end{tabular}
\end{table}

\subsection{Physical Feasibility Checks, Fidelity Scoring, and Validation}
\label{app:vcsim}

\paragraph{Sandboxed execution and canonicalization.}
During reconstruction, the agent operates offline with MuJoCo~3.5 and OSMesa rendering in a workspace containing only task inputs (no reference assets, scoring scripts, or evaluation renderers).
Final scoring runs in an isolated container that canonicalizes \texttt{submission/model.xml}: removing user-added ground planes and top-level freejoints, wrapping top-level bodies into one root, resetting \texttt{<option>} to standard defaults (gravity $(0,0,-9.81)\,\mathrm{m/s^2}$, $\Delta t=0.002$\,s, Euler, Newton, \texttt{noslip\_iterations=10}, parent--child collisions via \texttt{mjDSBL\_FILTERPARENT}), stripping all \texttt{<actuator>}, \texttt{<equality>}, \texttt{<tendon>}, \texttt{<keyframe>}, and \texttt{<sensor>} tags, and zeroing \texttt{gravcomp}.
Part centers use the surface-area-weighted centroid of visible geometry rather than declared inertial frames.

\paragraph{Physical feasibility gate and fidelity specification.}
A candidate enters $\mathcal C_{\mathrm{phys}}(q)$ only if it passes all six hard checks summarized in \cref{tab:checks}; any failure yields $R=0$.
For feasible submissions, the evaluator searches the four canonical yaw rotations $R_z(-90^\circ k)$ ($k\in\{0,1,2,3\}$) maximizing $0.20\,\bar{\mathrm{IoU}}(k)+0.35\,\mathrm{joint\_fit}(k)/\max(1,|G|)$, then computes the four sub-scores in \cref{tab:subscores} (re-normalizing weights over applicable terms; total mass is logged with zero weight).
Because candidate body and joint names are unconstrained, articulation and behavior evaluation are completely name-agnostic: joints are first paired via Hungarian matching on 16-view motion-mask IoU and centroid proximity, and each matched visible joint is then probed independently on a fixed base using joint-space generalized force (\texttt{qfrc\_applied}) rather than named body wrenches.

\begin{table}[!t]
\caption{\textbf{Six hard physical feasibility checks in \simenv{}.} Any failed or unmeasured check sets $R=0$. $L$ and $L_{\mathrm{part}}$ denote object and movable-part bounding-box diagonals.}
\label{tab:checks}
\centering
\footnotesize
\setlength{\tabcolsep}{6pt}
\renewcommand{\arraystretch}{1.12}
\begin{tabularx}{\linewidth}{@{}lL{3.1cm}>{\raggedright\arraybackslash}X@{}}
\toprule
ID & Check & Exact pass criterion and threshold \\
\midrule
1 & Clean MJCF loading & XML parses cleanly and compiles in MuJoCo into a single valid body tree. \\
2 & Explicit collisions & Contains at least one active colliding geom (excluding \texttt{contype=0}, \texttt{conaffinity=0}). \\
3 & Gravity equilibrium & Root 6-DOF drop from $0.05$\,m for $3.0$\,s ($\Delta t=0.002$\,s, joints pinned): positive movable mass, tilt $\le 10.0^\circ$, slide $\le 0.10$\,m, sink $\le 30.0$\,mm (exempt for mounted profiles). \\
4 & Non-interpenetration & At rest with \texttt{<contact><exclude>} stripped, max inter-group contact penetration $d_{\mathrm{pen}} \le \max(5.0\,\mathrm{mm},\, 0.025 L)$. \\
5 & Kinematic attachment & Movable-to-parent weld-composite AABB gap $\le \max(0.05\,\mathrm{m},\, 0.05 L_{\mathrm{part}})$; every composite with mass $>10^{-6}$\,kg has $\ge 1$ collider. \\
6 & Numerical stability & Across all rollouts ($\Delta t=\max(2{\times}10^{-4},\Delta t_0 L/0.10)$ if $L<0.10$\,m): zero non-memory MuJoCo warnings, finite states, and $\max|\ddot q|\le 10^8$. \\
\bottomrule
\end{tabularx}
\end{table}

\begin{table}[!t]
\caption{\textbf{Fidelity sub-score formulas and force-probing protocol.} Applied to physically feasible submissions after canonical yaw alignment $R_z(-90^\circ k)$ (weights sum to $1$).}
\label{tab:subscores}
\centering
\footnotesize
\setlength{\tabcolsep}{6pt}
\renewcommand{\arraystretch}{1.15}
\begin{tabularx}{\linewidth}{@{}lL{1.5cm}>{\raggedright\arraybackslash}X@{}}
\toprule
Axis & Weight & Formulation and probing details \\
\midrule
Scale & $3/18$ & $s_{\mathrm{scale}}=\frac{1}{3}\sum_{i\in\{x,y,z\}}\max(0,\,1-|\ln(e_i^{\mathrm{cand}}/e_i^{\mathrm{ref}})|/\ln 2)$ on yaw-aligned extents ($2\times$ error gives $0$). \\
Shape & $4/18$ & $s_{\mathrm{shape}}=\frac{1}{2}(\mathrm{IoU}_{\mathrm{closed}}+\mathrm{IoU}_{\mathrm{open}})$ over 16 self-normalized views ($\text{elev}\in\{-15^\circ,-45^\circ\}\times 8$ azimuths, $192{\times}144$; open at $95\%$ travel). \\
Articulation & $7/18$ & Hungarian matching on $M_{g,c}=\max(\mathrm{MI}_{g,c},\mathrm{MP}_{g,c})>0.02$ (16-view motion-mask IoU $\mathrm{MI}$ and centroid proximity $\mathrm{MP}=\max(0,1-\|p_g-R_zp_c\|_2/0.15)$). Matched visible pairs average 6 equal terms: type match, axis angle ($\le 45^\circ$), displacement direction, hinge-line distance ($\le 0.10$), log travel range ($\ln 2$), and $\mathrm{MI}_{g,c}$; total divides by $|G_{\mathrm{vis}}|+n_{\mathrm{unmatched}}$. \\
Behavior & $4/18$ & Matched visible joints are actuated independently via \texttt{qfrc\_applied} toward their farther limit ($95\%$ travel) across a 10-step force ladder $\alpha\in(0.34,\dots,16)\cdot m_{\mathrm{sub}}gr$ (escalating on $0.5$\,s stall up to $12$\,s, held $\approx 0.5$\,s, released from rest for $2.0$\,s) for $f\in\{0.95,1.0,1.05\}$. Per-tier score averages opening match, force-tier agreement ($|\log_2(\alpha_c/\alpha_g)|/3$), and post-release retention into $s_{\mathrm{push}}$; standing objects combine $0.75\,s_{\mathrm{push}}+0.25\,s_{\mathrm{stab}}$ (critical incline tilt $\phi$ up to $10^\circ$ ref), mounted objects use $s_{\mathrm{push}}$. \\
\bottomrule
\end{tabularx}
\end{table}

\paragraph{Evaluator validation, sensitivity, and reproducibility.}
All 6,311 reference assets pass the physical checks; across a 644-asset audit subset, self-evaluation of ground-truth references averages $0.980$.
To verify reward sensitivity, we progressively corrupted a reference asset (\cref{tab:monotonic}), confirming strict monotonic degradation from $0.988$ down to $0.186$ for a rigid unarticulated box.
The evaluator additionally passed all 30 adversarial integrity tests (covering gravity tampering, hidden ballast, and injected motors) and scored all 5,410 valid submissions produced during zero-shot SFT data collection (\cref{app:harness}) with zero runtime failures.
To facilitate reproducibility, we will publicly release the \simenv{} deterministic physics evaluator, asset curation and verification scripts, agent harness, and trained model weights upon publication.

\begin{table}[!htbp]
\caption{\textbf{Reward sensitivity to controlled physical perturbations.} Rule-based \simenv{} scores under progressively stronger geometric and kinematic corruptions applied to a reference asset.}
\label{tab:monotonic}
\centering
\small
\begin{tabular}{lc}
\toprule
Object variant & Reward \\
\midrule
Ground-truth reference model & 0.988 \\
Reversed hinge orientation & 0.798 \\
Rescaled bounding dimensions & 0.680 \\
Incorrect joint type (hinge $\leftrightarrow$ slide) & 0.582 \\
Severely misaligned articulation & 0.454 \\
Rigid unarticulated box approximation & 0.186 \\
\bottomrule
\end{tabular}
\end{table}

\FloatBarrier
\section{Implementation, Training, and RL Diagnostics}
\label{app:training}

\subsection{Agent Harness, SFT Initialization, and Hyperparameters}
\label{app:harness}

\paragraph{Agent harness and interaction budgets.}
\agent{} provides four tools (shell execution, file editing, image inspection, and plan updates) within a 256K-token context window, triggering automatic context summarization once history exceeds 196,608 tokens.
To preserve KV-cache prefix reuse across long multi-turn rollouts, earlier reasoning traces are retained verbatim and rendered preview images reuse identical JPEG byte streams (quality 90), while exact input and output token IDs are logged at every turn for on-policy RL.
With more than 30 rendered images in context, a model call takes roughly $7.0$\,s versus $22.5$\,s in the native Codex CLI, enabling $15$--$20\%$ more turns under fixed wall-clock budgets.
In \simenv{}, RL rollouts and validation use a 90-turn budget, while external transfer benchmarks use their native budgets.

\paragraph{Self-generated SFT initialization.}
Sampling zero-shot trajectories from Qwen4-35B-A3B on the training pool under a 120-turn collection budget produced 6,491 trajectories, of which 5,410 yielded valid submissions scored by the evaluator.
Filtering for trajectories with reward $R\geq 0.75$, passing integrity checks, active visual inspection of a MuJoCo rendering, completion within 110 turns, and at most two trajectories per object yielded 587 trajectories spanning 500 objects (629 compacted segments totaling 61.86M tokens).
Two epochs of SFT required approximately 11 hours on eight H200 GPUs.

\begin{table}[!htbp]
\caption{\textbf{Training hyperparameters.} Configurations for self-bootstrapped SFT and on-policy RL; both stages keep the vision encoder and projector frozen.}
\label{tab:hyperparams}
\centering
\small
\renewcommand{\arraystretch}{1.12}
\begin{adjustbox}{max width=\linewidth}
\begin{tabular}{@{}lll@{}}
\toprule
Setting & Supervised fine-tuning & On-policy reinforcement learning \\
\midrule
Initialization & Qwen4-35B-A3B & VisionCoder-SFT \\
MoE router & Frozen & Trainable with routing replay \\
Training data & 587 trajectories & 16 objects $\times$ 8 rollouts per update \\
Objective & Token cross-entropy & RLOO with token-level TIS \\
Learning rate & $10^{-5} \to 10^{-6}$ & $3\times10^{-6}$, constant \\
Updates & 78 over two epochs & 60 (one per rollout batch) \\
\bottomrule
\end{tabular}
\end{adjustbox}
\end{table}

\Cref{tab:hyperparams} summarizes the main optimization settings.
During SFT, we additionally freeze Qwen4's Per-Layer Embedding (PLE) and Qwen Sparse Attention (QSA) modules alongside the vision encoder, projector, and MoE router; during RL, only the vision encoder and projector remain frozen.
During RL, the maximum training sequence length is 212,992 tokens, both weight decay and KL penalty are set to zero, and RLOO advantages are left unscaled.

\subsection{Cross-Engine RL Stability and Execution Convergence}
\label{app:stability}

\begin{figure}[!htbp]
\centering
\begin{subfigure}[b]{0.46\linewidth}
  \centering
  \includegraphics[width=\linewidth]{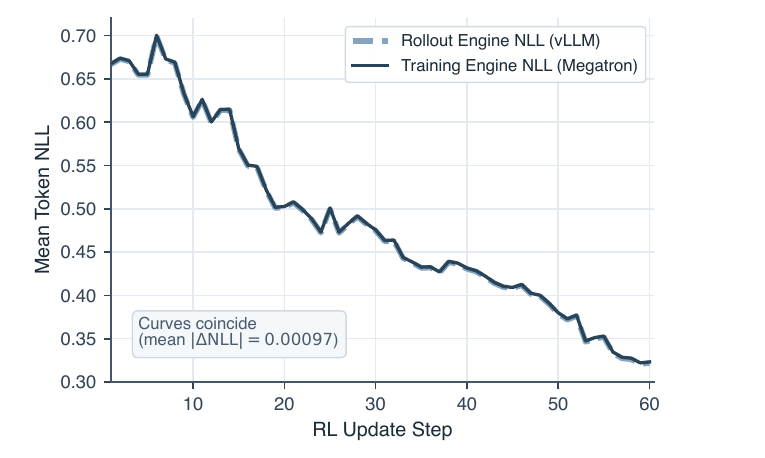}
  \caption{Policy NLL alignment (vLLM vs.\ Megatron)}
  \label{fig:rl_stability_nll}
\end{subfigure}\hfill
\begin{subfigure}[b]{0.46\linewidth}
  \centering
  \includegraphics[width=\linewidth]{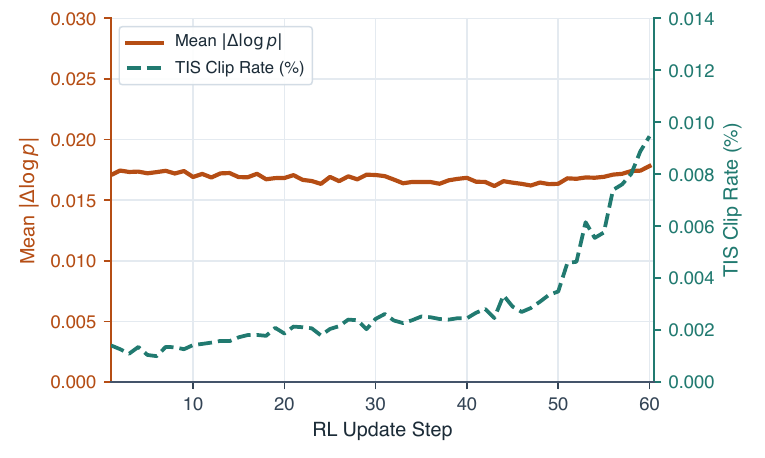}
  \caption{Training--inference drift and TIS clipping}
  \label{fig:rl_stability_drift}
\end{subfigure}\\[4pt]
\begin{subfigure}[b]{0.46\linewidth}
  \centering
  \includegraphics[width=\linewidth]{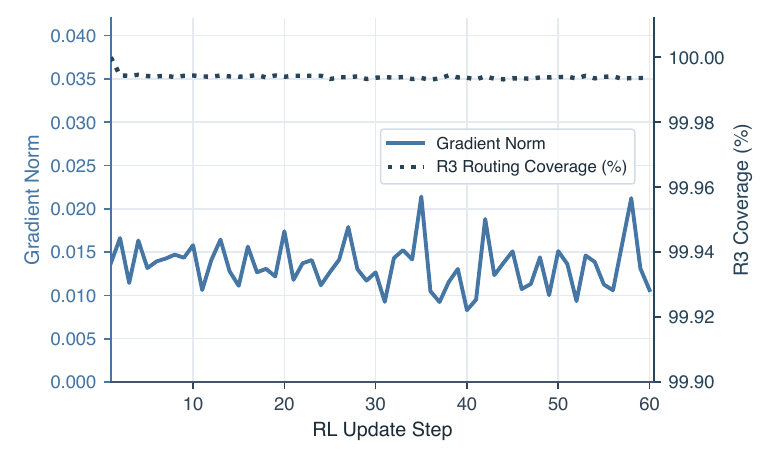}
  \caption{R3 routing replay coverage and gradient norm}
  \label{fig:rl_stability_r3}
\end{subfigure}\hfill
\begin{subfigure}[b]{0.46\linewidth}
  \centering
  \includegraphics[width=\linewidth]{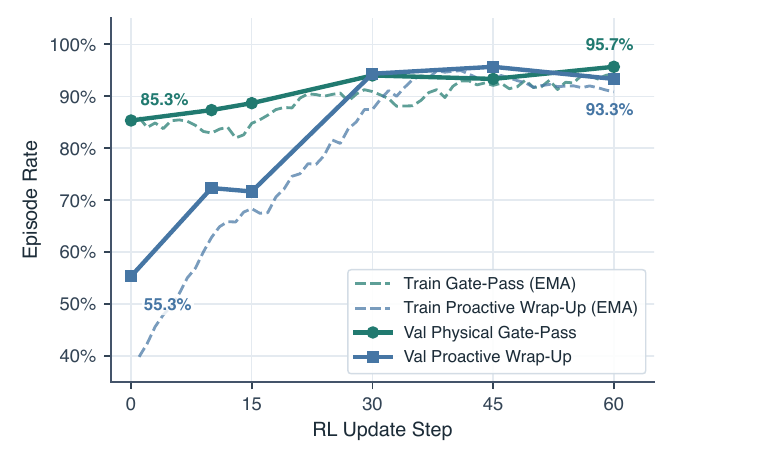}
  \caption{Physical validity and proactive wrap-up}
  \label{fig:rl_stability_exec}
\end{subfigure}
\caption{\textbf{Cross-engine RL stability and execution convergence.} Unsmoothed vLLM--Megatron alignment diagnostics over 60 steps \subref{fig:rl_stability_nll}--\subref{fig:rl_stability_r3}, alongside physical-check pass rate and proactive wrap-up rate \subref{fig:rl_stability_exec} (train EMA $\alpha=0.25$; validation unsmoothed).}
\label{fig:rl_stability}
\end{figure}

Rollouts are served by four 2-GPU vLLM replicas, while policy updates run in Megatron with 8-way context and expert parallelism on the same eight H200 GPUs.
Across all 60 RL steps (\cref{fig:rl_stability}a--c), R3 replays recorded expert routes across all 40 MoE layers with $99.99\%$ mean coverage (minimum $99.993\%$).
Rollout and trainer token negative log-likelihoods remain tightly aligned (mean $|\Delta\mathrm{NLL}| = 0.00097$), per-token log-probability drift stays flat around $0.017$ ($0.0162$--$0.0178$), the fraction of importance weights clipped at $2.0$ averages $0.003\%$ (remaining below $0.01\%$ throughout), and gradient norms stay cleanly bounded within $0.008$--$0.021$.
Over the same run (\cref{fig:rl_stability}d), validation physical check pass rate climbs from $85.3\%$ to $95.7\%$ and proactive wrap-up rises from $55.3\%$ to $93.3\%$ (peaking at $95.7\%$ at step~45).
\Cref{tab:val_cond} further decouples gate-pass gains from conditional fidelity across steps~0 to~60: among submissions passing all six physical checks, static scale and shape saturate early ($+0.037$ and $+0.017$), whereas articulation ($+0.033$) and force-response behavior ($+0.098$) drive $77.9\%$ of the weighted conditional quality gain ($3.5\times$ static geometry; $2.5\times$ unweighted).

\begin{table}[!htbp]
\caption{\textbf{Gate-conditioned validation reward decomposition across RL steps.} Mean per-component fidelity scores conditioned strictly on validation submissions passing all six physical feasibility checks (two-seed mean, 300 episodes per step). $R_{\mathrm{cond}}$ denotes the weighted sum over gate-passing submissions and $R$ the unconditional validation reward.}
\label{tab:val_cond}
\centering
\small
\setlength{\tabcolsep}{7pt}
\renewcommand{\arraystretch}{1.08}
\begin{tabular}{@{}lccccccc@{}}
\toprule
RL Step & Gate Pass\,$\uparrow$ & Scale\,$\uparrow$ & Shape\,$\uparrow$ & Articulation\,$\uparrow$ & Behavior\,$\uparrow$ & $R_{\mathrm{cond}}$\,$\uparrow$ & Total $R$\,$\uparrow$ \\
\midrule
0 (SFT) & 85.3\% & 0.675 & 0.664 & 0.602 & 0.701 & 0.650 & 0.555 \\
10      & 87.3\% & 0.702 & 0.668 & 0.599 & 0.707 & 0.655 & 0.572 \\
15      & 88.7\% & 0.674 & 0.668 & 0.616 & 0.730 & 0.662 & 0.587 \\
30      & 94.0\% & 0.677 & 0.679 & 0.622 & 0.755 & 0.673 & 0.633 \\
45      & 93.3\% & 0.703 & 0.674 & 0.616 & 0.779 & 0.680 & 0.634 \\
\textbf{60} & \textbf{95.7\%} & \textbf{0.712} & \textbf{0.681} & \textbf{0.635} & \textbf{0.799} & \textbf{0.695} & \textbf{0.665} \\
\midrule
$\Delta$ (0$\to$60) & $+10.3$ pp & $+0.037$ & $+0.017$ & $+0.033$ & $+0.098$ & $+0.045$ & $+0.110$ \\
\bottomrule
\end{tabular}
\end{table}

\FloatBarrier
\subsection{Curriculum Sampling and Within-Object RLOO Filtering}
\label{app:curriculum}

To focus RL compute on informative training objects, we exclude assets on which zero-shot Qwen4-35B-A3B already exceeds $0.85$ and progressively raise the share of hard zero-score objects (where Qwen4-35B-A3B failed to submit or violated a physical check).
Each RL step draws 16 distinct objects without repetition across the 60 steps (960 unique objects in total) in three curriculum stages: 4 zero-score objects per batch in steps 1--15 (Stage~1), 5 in steps 16--45 (Stage~2), and 6 in steps 46--60 (Stage~3), keeping the mean batch zero-shot baseline steady near $0.30$ ($0.307$, $0.303$, and $0.301$, respectively).
The 60-step appearance-only control and full RL run draw from the same training object sequence.

\begin{figure}[!htbp]
\centering
\includegraphics[width=0.82\linewidth]{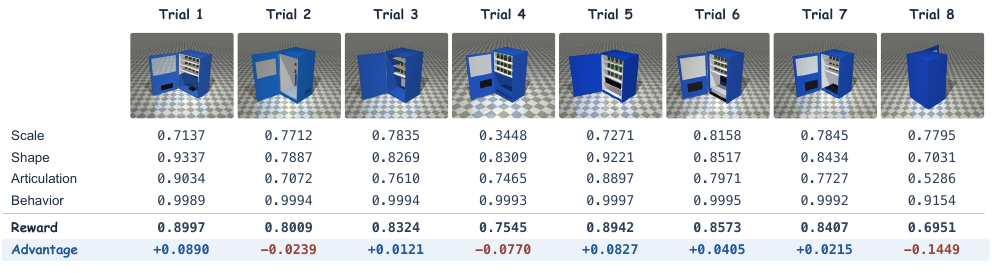}
\caption{\textbf{Within-object RLOO rollouts on a vending machine.} Eight physically valid rollouts from one update rendered from a fixed viewpoint, shown with per-component scores, total reward $R$, and leave-one-out advantage $A$.}
\label{fig:rollouts}
\end{figure}

After rolling out all $G=8$ trajectories for each object, groups with reward range $\max_i R_{qi}-\min_i R_{qi}<0.08$ are omitted from the gradient step because they provide negligible contrastive signal.
For retained groups, all eight trajectories, including zero-reward failures, are kept, and their leave-one-out advantages satisfy $\sum_{i=1}^G A_{qi}=0$ prior to token weighting.
\Cref{fig:rollouts} illustrates this within-object signal on a vending machine task: although Trials~1 and~4 both achieve near-perfect behavior scores ($\approx 1.0$), Trial~4 loses points on scale and articulation, earning a total reward of $0.7545$ and a negative advantage ($-0.0770$), whereas Trial~1 earns $0.8997$ against a peer mean of $0.8107$ (advantage $+0.0890$).

\section{Inference Efficiency}
\label{app:efficiency}

\begin{figure}[H]
\centering
\includegraphics[width=0.75\linewidth]{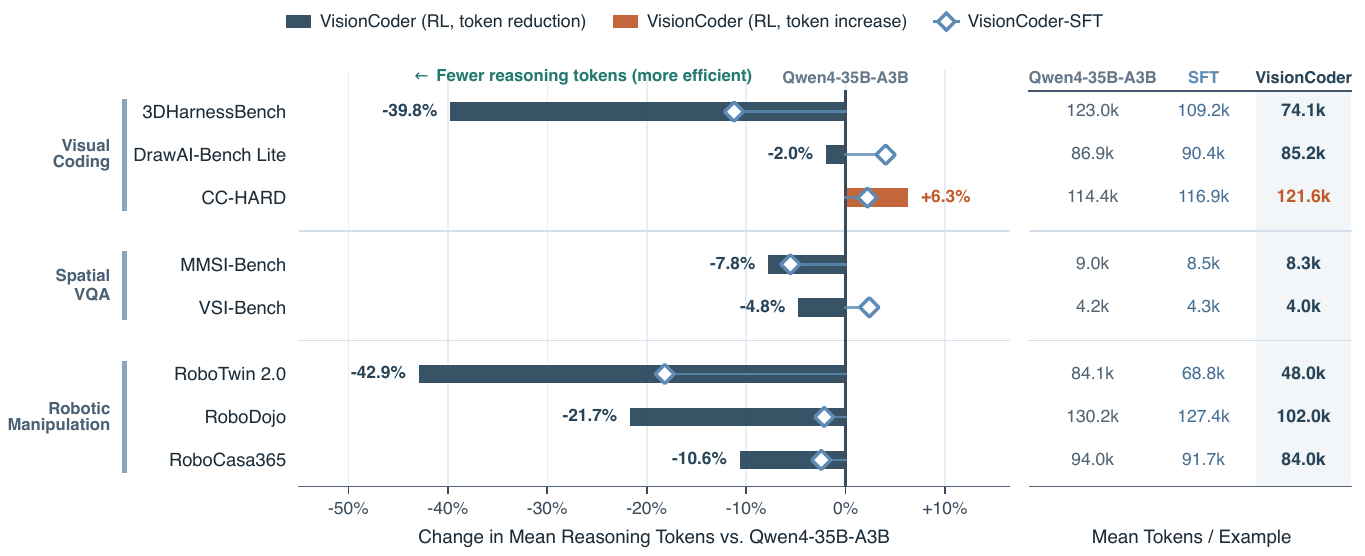}
\caption{\textbf{Inference reasoning-token usage across transfer benchmarks.} Relative change versus Qwen4-35B-A3B for \model{} (bars) and VisionCoder-SFT (diamonds), paired with exact mean reasoning tokens per example (right) under matched reasoning-effort settings.}
\label{fig:cot}
\end{figure}

\Cref{fig:cot} compares mean reasoning tokens per task, question, or episode for Qwen4-35B-A3B \citep{qwen2026qwen4}, VisionCoder-SFT, and \model{} across all eight transfer benchmarks under identical reasoning-effort settings.
Relative to Qwen4-35B-A3B, \model{} reduces reasoning tokens on seven of eight benchmarks, with the largest savings on RoboTwin~2.0 ($-43\%$), 3DHarnessBench ($-40\%$), and RoboDojo ($-22\%$).

\clearpage
\section{Extended Benchmark Results}
\label{app:extended_results}

\Cref{tab:detail_vqa} lists extended baseline comparisons for tool-free spatial question answering on VSI-Bench and MMSI-Bench, \cref{tab:vsi_subtasks} breaks down VSI-Bench across all eight subtasks, and \cref{tab:detail_code} provides full per-metric breakdowns across all three visual coding benchmarks (3DHarnessBench, CC-HARD, and DrawAI-Bench Lite).

\begin{table}[!htbp]
\caption{\textbf{Extended results on spatial VQA benchmarks.} Single-pass, tool-free evaluation on VSI-Bench (8-task mean) and MMSI-Bench (accuracy). ``--'': unreported; best among Qwen4-35B-A3B, VisionCoder-SFT, and \model{} in bold.}
\label{tab:detail_vqa}
\centering
\small
\setlength{\tabcolsep}{12pt}
\renewcommand{\arraystretch}{1.12}
\begin{tabular}{@{}lcc@{}}
\toprule
Model & VSI-Bench\,$\uparrow$ & MMSI-Bench\,$\uparrow$ \\
\midrule
GPT-6 Astra \citep{openai2026gpt6astra}          & 48.8\% & 69.1\% \\
GPT-4o \citep{openai2024gpt4o}                   & 34.0\% & 30.3\% \\
Grok-4 \citep{xai2025grok4}                      & 47.9\% & 37.8\% \\
InternVL3-78B \citep{zhu2025internvl3}           & 47.6\% & 30.5\% \\
Qwen2.5-VL-72B \citep{bai2025qwen25vl}           & 35.8\% & 32.5\% \\
LLaVA-OneVision-72B \citep{li2024llavaonevision} & 40.2\% & --     \\
LLaVA-Video-72B \citep{zhang2024llavavideo}      & 40.9\% & --     \\
\midrule
Qwen4-35B-A3B \citep{qwen2026qwen4}              & 30.3\% & 51.0\% \\
VisionCoder-SFT                                  & 30.7\% & 50.0\% \\
VisionCoder                                      & \textbf{33.7\%} & \textbf{53.5\%} \\
\bottomrule
\end{tabular}
\end{table}

\begin{table}[!htbp]
\caption{\textbf{Per-subtask breakdown on VSI-Bench.} Accuracy for multiple-choice subtasks and mean relative accuracy for numerical subtasks; $\Delta$ reports percentage-point (pp) change from Qwen4-35B-A3B to \model{}. Best per row in bold.}
\label{tab:vsi_subtasks}
\centering
\small
\setlength{\tabcolsep}{8pt}
\renewcommand{\arraystretch}{1.12}
\begin{tabular}{@{}lcccc@{}}
\toprule
VSI-Bench subtask & Qwen4-35B-A3B \citep{qwen2026qwen4} & VisionCoder-SFT & VisionCoder & $\Delta$ (RL vs.\ Qwen4) \\
\midrule
\multicolumn{5}{@{}l}{\textbf{Multiple choice (accuracy)}} \\
Route planning     & 39.2\% & 37.6\% & \textbf{50.0\%} & $+10.8$ pp \\
Relative direction & 26.4\% & 24.7\% & \textbf{32.5\%} & $+6.1$ pp \\
Relative distance  & 36.8\% & 37.3\% & \textbf{37.9\%} & $+1.1$ pp \\
Appearance order   & \textbf{29.0\%} & 25.7\% & 26.9\% & $-2.1$ pp \\
\midrule
\multicolumn{5}{@{}l}{\textbf{Numerical (mean relative accuracy)}} \\
Room size          & 32.3\% & 29.3\% & \textbf{38.9\%} & $+6.5$ pp \\
Object size        & 37.7\% & 42.8\% & \textbf{43.5\%} & $+5.8$ pp \\
Object count       & 20.4\% & \textbf{24.5\%} & 20.7\% & $+0.3$ pp \\
Absolute distance  & 20.6\% & \textbf{23.3\%} & 19.6\% & $-1.0$ pp \\
\midrule
\textbf{Task average} & 30.3\% & 30.7\% & \textbf{33.7\%} & \textbf{$+3.4$ pp} \\
\bottomrule
\end{tabular}
\end{table}

\begin{table}[!t]
\caption{\textbf{Extended results on visual coding benchmarks.} Full perceptual and geometric metrics on 3DHarnessBench (Blender; official invalid penalty on CD, median Betti), CC-HARD (HTML), and DrawAI-Bench Lite (SVG; valid-only error averages). Best among Qwen4-35B-A3B, VisionCoder-SFT, and \model{} in bold.}
\label{tab:detail_code}
\centering
\footnotesize
\setlength{\tabcolsep}{4.0pt}
\renewcommand{\arraystretch}{1.12}

\begin{tabular*}{\linewidth}{@{\extracolsep{\fill}}lccccc@{}}
\toprule
\multicolumn{6}{c}{\textbf{3DHarnessBench (image to Blender)}} \\
\midrule
Model & SigLIP2\,$\uparrow$ & DINOv2-L\,$\uparrow$ & Uni3D I-3D\,$\uparrow$ & Chamfer\,$\downarrow$ & Betti\,$\downarrow$ \\
\midrule
Fable 5 \citep{anthropic2026fable5}              & 0.913 & 0.731 & 0.340 & 0.012 & 0.815 \\
Opus 5 \citep{anthropic2026opus5}                & 0.910 & 0.704 & 0.340 & 0.015 & 0.830 \\
GPT-5.6 Sol \citep{openai2026gpt56}              & 0.915 & 0.714 & 0.332 & 0.016 & 1.000 \\
Kimi K3 \citep{moonshot2026kimik3}               & 0.896 & 0.664 & 0.332 & 0.020 & 0.893 \\
Qwen 3.8 Max \citep{qwen2026qwen38}              & 0.913 & 0.731 & 0.346 & 0.017 & 0.835 \\
Gemini 3.1 Pro \citep{google2026gemini31pro}     & 0.904 & 0.692 & 0.335 & 0.016 & 0.776 \\
MiniMax M3 \citep{minimax2026m3}                 & 0.833 & 0.490 & 0.263 & 0.028 & 0.921 \\
GPT-6 Astra \citep{openai2026gpt6astra}          & 0.941 & 0.808 & 0.345 & 0.010 & 0.892 \\
DeepSeek-V4.1-Flash \citep{deepseek2026v41flash} & 0.872 & 0.615 & 0.312 & 0.021 & 0.935 \\
Qwen3.8-27B \citep{qwen2026qwen38}               & 0.436 & 0.273 & 0.159 & 0.073 & 0.869 \\
CodingDINO \citep{yu2026codingdino}              & 0.887 & 0.648 & 0.323 & 0.021 & 0.971 \\
\midrule
Qwen4-35B-A3B \citep{qwen2026qwen4}              & 0.901 & 0.698 & 0.333 & 0.019 & \textbf{0.770} \\
VisionCoder-SFT                                  & 0.905 & \textbf{0.723} & 0.339 & 0.018 & 0.821 \\
VisionCoder                                      & \textbf{0.922} & 0.718 & \textbf{0.344} & \textbf{0.012} & 0.824 \\
\bottomrule
\end{tabular*}

\par\vspace{10pt}
\begin{tabular*}{\linewidth}{@{\extracolsep{\fill}}lcccccc@{}}
\toprule
\multicolumn{7}{c}{\textbf{CC-HARD (image to HTML)}} \\
\midrule
Model & TreeBLEU\,$\uparrow$ & TreeROUGE\,$\uparrow$ & CLIP\,$\uparrow$ & VisualScore\,$\uparrow$ & Block-Match\,$\uparrow$ & Color\,$\uparrow$ \\
\midrule
GPT-4o \citep{openai2024gpt4o}                   & 0.090 & --    & 0.790 & 0.760 & --    & --    \\
DeepSeek-V4.1-Flash \citep{deepseek2026v41flash} & 0.379 & 0.135 & 0.870 & 0.894 & 0.831 & 0.887 \\
Qwen3.8-27B \citep{qwen2026qwen38}               & 0.421 & 0.158 & 0.822 & 0.768 & 0.566 & 0.761 \\
CodingDINO \citep{yu2026codingdino}              & 0.353 & 0.131 & 0.898 & 0.922 & 0.877 & 0.934 \\
\midrule
Qwen4-35B-A3B \citep{qwen2026qwen4}              & 0.326 & 0.118 & 0.848 & 0.879 & 0.853 & 0.896 \\
VisionCoder-SFT                                  & 0.355 & \textbf{0.127} & 0.869 & 0.919 & 0.894 & 0.935 \\
VisionCoder                                      & \textbf{0.358} & 0.124 & \textbf{0.926} & \textbf{0.956} & \textbf{0.928} & \textbf{0.975} \\
\bottomrule
\end{tabular*}

\par\vspace{10pt}
\begin{adjustbox}{max width=\linewidth}
\begin{tabular}{@{}lccccccc@{}}
\toprule
\multicolumn{8}{c}{\textbf{DrawAI-Bench Lite (image to editable SVG)}} \\
\midrule
Model & SSIM\,$\uparrow$ & Edge F1\,$\uparrow$ & MSE\,$\downarrow$ & Text F1\,$\uparrow$ & Text-box recall\,$\uparrow$ & Region MSE\,$\downarrow$ & Formula edit.\,$\uparrow$ \\
\midrule
Crafter (GPT-5.5) \citep{zhao2026crafter}          & 0.666 & 0.447 & 0.059 & 0.832 & 0.487 & 0.110 & 0.892 \\
Edit-Banana (GPT-5.5) \citep{bitdatalab2025editbanana} & 0.563 & 0.275 & 0.141 & 0.159 & 0.197 & 0.227 & 0.644 \\
DeepSeek-V4.1-Flash \citep{deepseek2026v41flash}   & 0.632 & 0.329 & 0.061 & 0.777 & 0.324 & 0.147 & 0.680 \\
Qwen3.8-27B \citep{qwen2026qwen38}                 & 0.604 & 0.165 & 0.075 & 0.760 & 0.089 & 0.178 & 0.280 \\
CodingDINO \citep{yu2026codingdino}                & 0.689 & 0.510 & 0.048 & 0.817 & 0.558 & 0.107 & 0.937 \\
\midrule
Qwen4-35B-A3B \citep{qwen2026qwen4}                & 0.677 & 0.571 & 0.036 & 0.775 & 0.638 & 0.095 & 0.868 \\
VisionCoder-SFT                                    & 0.706 & 0.578 & 0.036 & 0.810 & 0.677 & 0.097 & 0.971 \\
VisionCoder                                        & \textbf{0.726} & \textbf{0.603} & \textbf{0.035} & \textbf{0.823} & \textbf{0.705} & \textbf{0.093} & \textbf{0.988} \\
\bottomrule
\end{tabular}
\end{adjustbox}
\end{table}

\end{document}